\documentclass[12pt]{article}

\usepackage[T1]{fontenc}
\usepackage{mathptmx}
\usepackage{amsmath,amssymb,amsfonts}
\usepackage[numbers,sort&compress]{natbib}
\usepackage{dsfont}
\usepackage{xcolor}
\usepackage{gensymb}
\usepackage{rotating}
\usepackage{subcaption}
\usepackage{caption}
\usepackage{booktabs}
\usepackage{tabularx}
\usepackage{array}
\usepackage{placeins}
\usepackage[hidelinks]{hyperref}
\usepackage[shortlabels]{enumitem}
\usepackage{graphicx}
\usepackage{tikz}
\usetikzlibrary{arrows.meta,positioning}
\usepackage[margin=1in]{geometry}
\usepackage{amsthm}

\newtheorem{proposition}{Proposition}

\usepackage{libertine}
\usepackage{cleveref}
\usepackage[all,defaultlines=3]{nowidow}

\crefname{lemma}{lemma}{lemmas}
\Crefname{lemma}{Lemma}{Lemmas}
\crefname{theorem}{theorem}{theorems}
\Crefname{theorem}{Theorem}{Theorems}
\crefname{proposition}{proposition}{propositions}
\Crefname{proposition}{Proposition}{Propositions}
\crefname{corollary}{corollary}{corollaries}
\Crefname{corollary}{Corollary}{Corollaries}
\crefname{remark}{remark}{remarks}
\Crefname{remark}{Remark}{Remarks}
\crefname{assumption}{assumption}{assumptions}
\Crefname{assumption}{Assumption}{Assumptions}
\crefname{section}{Section}{Sections}
\Crefname{section}{Section}{Sections}
\crefname{subsection}{Section}{Sections}
\Crefname{subsection}{Section}{Sections}
\crefname{subsubsection}{Section}{Sections}
\Crefname{subsubsection}{Section}{Sections}
\crefname{equation}{Equation}{Equations}
\Crefname{equation}{Equation}{Equations}
\crefname{algorithm}{Algorithm}{Algorithms}
\Crefname{algorithm}{Algorithm}{Algorithms}
\crefname{figure}{Figure}{Figures}
\Crefname{figure}{Figure}{Figures}
\crefname{table}{Table}{Tables}
\Crefname{table}{Table}{Tables}
\crefname{appendix}{Appendix}{Appendices}
\Crefname{appendix}{Appendix}{Appendices}

\usepackage{threeparttable}
\usepackage{longtable}
\usepackage{makecell}
\usepackage{multicol}
\usepackage{multirow}
\usepackage{siunitx}
\usepackage{bm}
\usepackage{float}
\usepackage{wrapfig}
\usepackage{algorithm}
\usepackage{algpseudocode}
\usepackage{etoolbox}
\usepackage[normalem]{ulem}

\makeatletter
\renewcommand{\@maketitle}{%
  \newpage
  \begingroup
    \centering
    \let\footnote\thanks
    {\LARGE\@title\par}%
    \vskip 0.6em
    {\large
      \lineskip .5em
      \renewcommand{\arraystretch}{0.85}%
      \begin{tabular}[t]{c}%
        \@author
      \end{tabular}\par}%
    \ifx\@date\@empty\else
      \vskip 0.5em
      {\large\@date}%
    \fi
  \endgroup
  \par
  \vskip 0.5em}
\makeatother

\newcolumntype{C}[1]{>{\centering\arraybackslash}m{#1}}
\newcolumntype{L}[1]{>{\raggedright\arraybackslash}m{#1}}

\DeclareMathAlphabet{\pazocal}{OMS}{zplm}{m}{n}

\usepackage[utf8]{inputenc}
\usepackage{microtype}
\usepackage{nicefrac}
\usepackage{needspace}
\definecolor{tgmblue}{HTML}{2E75B6}
\definecolor{tgmorange}{HTML}{D9622B}

\usetikzlibrary{backgrounds,fit,calc,bayesnet}
\tikzstyle{latent} = [circle, draw, minimum size=1.2cm]
\tikzstyle{observed} = [circle, draw, fill=gray!30, minimum size=1.2cm]

\hypersetup{colorlinks=true,allcolors=.}

\newcommand{\resultmeanstd}[2]{\ensuremath{#1_{\textcolor{black!55}{#2}}}}

\title{Transductive Generative Modeling: Learning Robot Policies that can Extend to Unseen Conditions}
\author{
\small
\begin{tabular}{@{}ccc@{}}
Yating Lin$^{1}$ & Necmiye Ozay$^{1,2,\dagger}$ & Yixin Wang$^{3,\dagger}$
\end{tabular}\\[0.25em]
\small $^1$Department of Robotics\\
\small $^2$Department of Electrical Engineering and Computer Science\qquad
$^3$Department of Statistics\\
\small University of Michigan, Ann Arbor, USA\\
\footnotesize\texttt{\{yatinlin,necmiye,yixinw\}@umich.edu}
}
\date{}

\begin{document}
\addtocontents{toc}{\protect\setcounter{tocdepth}{-1}}

\maketitle
\begingroup
\renewcommand{\thefootnote}{\fnsymbol{footnote}}
\footnotetext[2]{Equal advising.}
\endgroup

\begin{abstract}
Conditional generative modeling enables learning multimodal robotic behaviors from demonstrations, while robust generalization to unseen conditions outside the training distribution remains a challenge. In this work, we propose Transductive Generative Modeling (TGM), an algorithm that leverages a transductive reparameterization of conditional generative models for Out-of-Support (OOS) generalization. This reparameterization allows some OOS conditions, which we call \emph{delta-representable}, to be represented by an in-support anchor and an in-support displacement. Rather than applying transduction directly to policy outputs, TGM applies a learned bilinear correction to the anchor-conditioned denoising function or velocity field in diffusion and flow matching models, respectively. We develop a multi-output bilinear parameterization with shared latent features, characterize its expressivity, and provide a Taylor interpretation that motivates the parameterization and reveals its underlying structural assumptions. We further adapt TGM to contact-rich manipulation through future-state prediction and learned inverse dynamics, and to visual observations through task-relevant keypoint representations. We instantiate TGM across multiple robotics tasks in simulation and in hardware, including navigation and manipulation, and evaluate its performance on different unseen conditions. Across all tasks, TGM outperforms existing methods and demonstrates more robust generalization under unseen conditions.
\end{abstract}

\section{Introduction}
Imitation learning lets robots acquire navigation and manipulation skills from
demonstrations. Conditional diffusion policies strengthen this approach by
representing distributions over actions or trajectories, including several
behaviors that accomplish the same task \cite{chi2025diffusionpolicy}. These
policies are usually trained over bounded ranges of goals, states, environment
configurations, and physical parameters. Deployment can place the robot beyond
those ranges. A target may lie on the other side of the workspace, an obstacle
may appear in an unseen region, or contact dynamics may differ from those in
the demonstrations. A policy that succeeds only within the demonstrated ranges
may require additional data to reliably operate in different conditions.

We study robotic imitation under Out-of-Support (OOS) conditions, a type of Out-of-Distribution (OOD) shift in which test conditions lie outside the training support. The \emph{support} of the training distribution is the
set of points for which every neighborhood has positive
probability. The robot needs to
produce an action or trajectory for a condition absent from the demonstration
support while preserving multiple valid behaviors when they exist. Arbitrary
OOS prediction is underdetermined because many policies agree on the
demonstrations and differ elsewhere. Robot tasks, however, can exhibit repeated
changes across conditions. A change in goal location or in a physical parameter
observed between two training conditions may also relate an unseen
condition to a demonstrated one. The central question is how a robot can reuse
these observed changes to act under an unseen combination of conditions.

\begin{figure}[!t]
\centering
  \begin{minipage}[c]{0.34\columnwidth}
    \includegraphics[width=\linewidth]{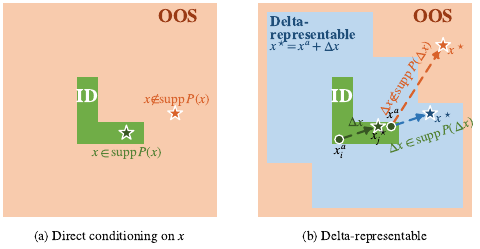}
  \end{minipage}\hfill
  \begin{minipage}[c]{0.66\columnwidth}
    \includegraphics[width=\linewidth]{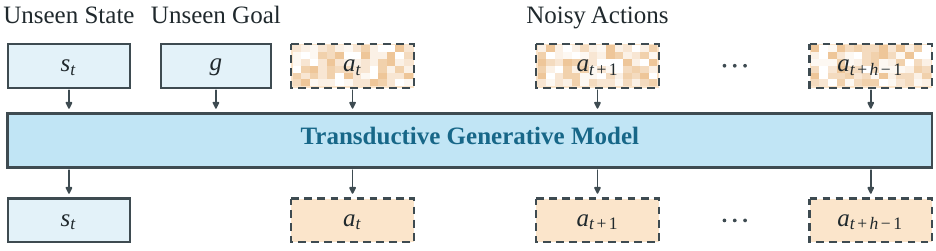}
  \end{minipage}
  \caption{\small \textbf{Left:} In-distribution (ID), Delta-representable, and OOS regions for an L-shaped training support. \textbf{Right:} TGM action prediction.}
  \label{fig:delta_representable_oos}
  
\end{figure}

\textbf{Main idea.} We propose Transductive Generative Modeling (TGM), a policy learning method for this robotic extrapolation problem. TGM builds on bilinear transduction \cite{2023-netanyahu-agrawal-Learning-to-Extrapolate-A-Transductive-Approach}, which represents an unseen query condition $x^\star$ as a sum of an anchor $x^a$ and a displacement $\Delta x$. A query $x^\star$ is called \emph{delta-representable} if $\Delta x=x^\star-x^a$ for some anchor $x^a$ and displacement $\Delta x$ that lie in their respective training marginal supports, illustrated in Fig.~\ref{fig:delta_representable_oos}, although the pair might not have been observed together. The earlier work focuses on point predictions, whereas  robotic tasks often admit multiple valid behaviors under the same condition. The key idea behind TGM is to apply transduction not directly to generate outputs, but to the functions governing the generative process. 

For diffusion and flow policies, the generated action depends on a denoising or
velocity field evaluated repeatedly during sampling. TGM evaluates this field at
the anchor condition and adds a learned bilinear correction. One embedding
describes the anchor and current sampling state, a second embedding describes
the relative change (i.e., displacement), and their products produce the correction for the unseen
query. Training uses pairs of demonstrated conditions. At deployment, TGM
retrieves a nearby anchor and reuses a relative change learned from other
training pairs. The corrected field then generates an action or action-chunk for
the current conditions. Specifically,  we implement TGM with Denoising Diffusion Probabilistic Models (DDPM)~\cite{ho2020denoisingdiffusionprobabilisticmodels}  and Flow Matching~\cite{lipman2023flowmatchinggenerativemodeling}.

\textbf{Why the parameterization can extrapolate.} One way to interpret or motivate TGM is through Taylor expansion. For a locally regular
denoising field, a Taylor expansion around the anchor separates each change into
a coefficient evaluated at the anchor and a polynomial feature of the relative
change. The bilinear correction learns this product structure without
derivative supervision. This interpretation requires bounded local derivatives,
sufficient bilinear rank, and training coverage of the marginal supports of
anchors and displacement. However, this interpretation does not
establish a guarantee for arbitrary OOS queries, unsupported changes, or
abrupt changes in the modeled transition.

In contact-rich manipulation, small changes in object pose can require abrupt changes in contact location or pushing direction, so the state-to-action map may not satisfy the local smoothness used by direct policy prediction. TGM handles these tasks by generating the next state and recovering the corresponding action with a learned local inverse-dynamics model. The transductive operation then acts on state transitions rather than directly on a discontinuous action map. Beyond local smoothness, TGM requires differences between conditioning inputs to reflect task-relevant changes. Euclidean differences in the raw image space may not capture the underlying geometric changes relevant to the task, therefore, for image observations, we predict task-relevant keypoints and combine them with robot proprioception to form a structured conditioning input for transduction.

We evaluate TGM on robotic tasks with unseen goals, obstacle configurations,
states, and physical parameters. The experiments ask whether TGM
improves on deterministic bilinear transduction, preserves multimodal behavior,
handles contact-rich action discontinuities, and generalizes to unseen conditions from image observations. On the four-task Bilinear
Transduction benchmark, TGM matches the lowest reported error among learned
methods on Reach and attains the lowest final-distance error on Push, Slider,
and Adroit. 
On multimodal Dubins obstacle avoidance with OOS goals and
the unseen obstacle centered at $y=-0.5$, TGM-DDPM reduces OOS goal error
from $1.01\mathbin{\pm}1.14$ for conditional DDPM to
$0.33\mathbin{\pm}0.44$ and reduces the observed collision rate from
$25\%$ to $0\%$. TGM-Flow also achieves lower goal error at four of the five obstacle positions, it
does not improve Dubins goal error at $y=-0.5$ since its rollouts are more likely to leave the delta-support range. 
In the PushT evaluation, TGM with next state prediction
generation reduces OOS final distance from $55.28\mathbin{\pm}65.62$ to
$6.48\mathbin{\pm}6.56$ and $9.75\mathbin{\pm}7.58$ for TGM-DDPM and TGM-Flow, respectively.
On Kinova demonstrations evaluated in Isaac Sim, TGM-DDPM attains $90\%$ OOS placement success versus $0\%$ for Conditional DDPM. TGM-Flow achieves up to $100\%$ OOS placement success, depending on the number of sampling steps. On the physical robot evaluation, TGM also achieves placement success in 30 of 30 OOS trials.
Four main contributions of the paper are as follows:

\vspace{-2mm}
\begin{itemize}[leftmargin=*]
  \item We extend bilinear transduction to diffusion and flow policies by learning corrections to denoising and velocity fields for delta-representable unseen conditions.
  \item We develop a multi-output bilinear parameterization with shared latent features, characterize its expressivity, and provide a Taylor interpretation that reveals the structural assumptions underlying TGM.
  \item We adapt TGM to contact-rich manipulation through future-state prediction and learned inverse dynamics, and to image observations through keypoint representations that capture task-relevant information about objects and goals.
  \item We evaluate TGM in different simulated and physical robotic tasks involving unseen goals, states, obstacles, and physical parameters.

\end{itemize}

\section{Related Work}
\label{sec:related-work}

\paragraph{Transductive Learning and Extrapolation.}
Generalizing beyond the training support requires structural assumptions that constrain predictions under unseen inputs. Existing approaches exploit known symmetries, like geometric equivariance~\cite{simeonov2022neuraldescriptorfieldsse3equivariant} and periodicity~\cite{cho2025neuralfunctionslearningperiodic}, to generalize predictions beyond the training support. However, the relevant symmetries may be unknown, and distribution shifts in conditions may extend beyond those captured by known symmetries.
\citet{2023-netanyahu-agrawal-Learning-to-Extrapolate-A-Transductive-Approach} offer an alternative approach by introducing Bilinear Transduction, which predicts OOS inputs through anchor-displacement pairs.
\citet{pmlr-v195-simchowitz23a} also establish guarantees for bilinear combinatorial extrapolation through matrix completion.
Subsequent work by \citet{song2024compositionalconservatismtransductiveapproach} and \citet{kim2026compositional} extend transduction to offline reinforcement learning by seeking ID anchors and transferring task-relevant latent transformations across contexts, respectively.

\paragraph{Conditional Generative Modeling in Robotics.}
Conditional generative models capture multimodal distributions over robot actions and trajectories. \citet{pmlr-v162-janner22a} introduce Diffuser, formulating planning as trajectory denoising with reward guidance and conditioning. Later, \citet{chi2025diffusionpolicy} propose Diffusion Policy, generating action chunks conditioned on observations. \citet{ajay2023conditionalgenerativemodelingneed} propose Decision Diffuser, generating state trajectories conditioned on returns, constraints, or skills and recovering actions through a learned inverse-dynamics model. To improve geometric generalization, \citet{ze20243ddiffusionpolicygeneralizable} introduce 3D Diffusion Policy using compact point-cloud representations, and \citet{Ryu_2024_CVPR} combine SE(3) bi-equivariance with diffusion-based pose generation in Diffusion-EDFs. Flow Matching~\cite{lipman2023flowmatchinggenerativemodeling} provides another approach to conditional action generation. \citet{chisari2025learningroboticmanipulationpolicies} investigate conditional flow matching with point-cloud in PointFlowMatch, while \citet{zhang2025flowpolicyenablingfastrobust} develop FlowPolicy, using consistency flow matching to enable single-step action generation. Beyond robotics, \citet{rubbi2026shortestpathflowmatchingmixtureconditioned} improve generation under unseen conditions through mixture-conditioned flow matching. These studies motivate the use of expressive generative models while highlighting complementary roles for geometric representations and the treatment of conditions in generalization.

\paragraph{Imitation Learning under Distribution Shift.}
Distribution shift poses a central challenge in imitation learning, as policies may drift from the expert state distribution during execution or struggle to generalize to unseen environments and goals. Prior work mainly addresses this challenge through additional environment interactions, demonstration augmentation, and model-based control. \citet{lee2025diffdaggeruncertaintyestimationdiffusion} introduce Diff-DAgger, using diffusion-policy uncertainty to request expert corrections during rollouts and update the policy.
\citet{mandlekar2023mimicgendatagenerationscalable} propose MimicGen to augment demonstrations through trajectory adaptation and rollouts, while \citet{xue2025demogensyntheticdemonstrationgeneration} use synthetic point-cloud editing in DemoGen to eliminate these rollouts.
\citet{Neural_Dynamics_Augmented_Diffusion_Policy} augment diffusion policies with learned dynamic models for model-based planning, and \citet{sun2025latentpolicybarrierlearning} introduce Latent Policy Barrier to steer actions toward the expert distribution.
However, these approaches primarily address state-distribution shift through corrective training, planning, or recovery, with several requiring additional interaction data. 
TGM takes a complementary approach, applying a delta-representable transductive parameterization to OOS conditioning inputs, including states, environment configurations, physical parameters, and goals, without additional data collection or simulation rollouts.

In an independent and concurrent paper,\footnote{TGM was submitted for peer review in September 2026.}~\citet{jung2026bilinear} introduce Bilinear Flow Policy (BFP) that also builds on bilinear transduction~\cite{2023-netanyahu-agrawal-Learning-to-Extrapolate-A-Transductive-Approach} to generate multimodal robot policy under unseen conditions. TGM  differs from BFP in a few fundamental aspects, including the generative parameterization, theoretical analysis, discontinuity handling and visual representation. BFP applies bilinear transduction to the conditional velocity field, and its theoretical analysis focuses on bounding extrapolation error. TGM proposes a multi-output bilinear correction for DDPM and flow matching, which admits a Taylor expansion interpretation under local regularity assumptions. To accommodate discontinuous state-to-action mappings in contact-rich tasks that may violate these assumptions, TGM predicts state transitions and recovers actions through local inverse dynamics. For visual representation, BFP leverages frozen pretrained image features and numerical goals. TGM instead handles image observations differently by using keypoints to encode objects, along with goal information directly from images.

\section{Preliminaries}
\paragraph{Setup and Notation.}
\label{setup}

The superscript $\mathrm{target}$ denotes target quantities, $\theta$ denotes learned parameters, and $\star$ denotes query samples and their associated quantities.
Let $\mathcal{X}\subseteq\mathbb{R}^d$ and
$\mathcal{Y}\subseteq\mathbb{R}^m$ denote the conditioning input space and output space,
respectively. Each input $x\in\mathcal{X}$ induces a
conditional target distribution $p^{\mathrm{target}}(y\mid x)$ over
$y\in\mathcal{Y}$. Given a training dataset
${D}_{\mathrm{train}}=\{(x_i,y_i)\}_{i=1}^N$, coming from a training distribution $\mathcal{D}_{\mathrm{train}}$, our goal is to learn a conditional
generative model $p_\theta(y\mid x)$ that approximates
$p^{\mathrm{target}}(y\mid x)$.

\paragraph{Out-of-Support (OOS).} 
We say that test distribution $\mathcal{D}_{\mathrm{test}}$ has an
out-of-support distribution shift if 
$\mathbb{P}_{x\sim \mathcal{D}_{\mathrm{test}}}
\left[x\notin\operatorname{supp}(\mathcal{D}_{\mathrm{train}})\right]>0$. 
Minimizing the risk under OOS shifted test distribution
$\mathcal{D}_{\mathrm{test}}$ is referred to as the \emph{OOS extrapolation}.  However, without additional assumptions, {OOS extrapolation} is ill-posed.
\textbf{Delta-representable.} To make the \emph{extrapolation} problem tractable, we adopt the
transductive parameterization from prior work \cite{2023-netanyahu-agrawal-Learning-to-Extrapolate-A-Transductive-Approach} to express delta-representable OOS queries through anchor-delta pairs. Under this reparameterization, the training distribution can be rewritten as a joint
distribution over the anchor point $x^a \in \mathcal{X}$ and the displacement
$\Delta x\in\Delta\mathcal{X}$ where
$\Delta\mathcal{X}=
\{x-x^a\mid x,x^a\in\mathcal{X}\}$.
We assume that the test marginal distribution supports satisfy
$\operatorname{supp}(\mathcal{D}_{\mathrm{test},X})
\subseteq\operatorname{supp}(\mathcal{D}_{\mathrm{train},X})$
and
$\operatorname{supp}(\mathcal{D}_{\mathrm{test},\Delta X})
\subseteq\operatorname{supp}(\mathcal{D}_{\mathrm{train},\Delta X})$,
while the joint distributions can be out-of-support:
$\operatorname{supp}(\mathcal{D}_{\mathrm{test}})
\not\subseteq
\operatorname{supp}(\mathcal{D}_{\mathrm{train}})$. An OOS query $x^\star$ is \emph{delta-representable} if it can be written as $x^\star=x^a+\Delta x$ with $x^a$ and $\Delta x$ in these respective training marginal supports.

\paragraph{Bilinear Transduction.}
\label{bilinear_transduction}

This delta-representable parameterization motivates the bilinear representation \cite{2023-netanyahu-agrawal-Learning-to-Extrapolate-A-Transductive-Approach} to learn a function $\bar{h}_\theta(x^a,\Delta x)
=\langle f_{\theta}(x^a), g_{\theta}(\Delta x)\rangle$ that approximates the ground-truth mapping $h^{\mathrm{target}}(x^a+\Delta x)$ for an OOS input. Here, $f_\theta$ and $g_\theta$ are learnable embeddings that map the anchor and delta displacement from input space to a shared latent space $\mathbb{R}^r$ where $r$ is the rank of the bilinear embeddings. For multidimensional output space in $\mathbb{R}^m$, it has the form
\begin{align}
\left[\bar{h}_{\theta}(x^a,\Delta x)\right]_k
&=
\left\langle
f_{\theta,k}(x^a),
g_{\theta,k}(\Delta x)
\right\rangle.
\label{eq:bilinear-transduction}
\end{align}
Here, $[\bar{h}_{\theta}(x^a,\Delta x)]_k$ denotes the $k$th output
component, from $k=1,\ldots,m$, and $\langle\cdot,\cdot\rangle$ denotes the inner
product. At training time, it samples the anchor $(x^a,y^a)$ and query pairs $(x^\star,y^\star)$ from the training distribution and minimizes the loss between the predicted output and the ground truth output:
\begin{align}
\mathcal{L}(\theta)
&=
\underset{
(x^a,y^a),(x^\star,y^\star)
{\sim}\mathcal{D}_{\mathrm{train}}
}{\mathbb{E}}
\left[
\left\|
\bar{h}_{\theta}(x^a,x^\star-x^a)-y^\star
\right\|_2^2
\right].
\label{eq:bilinear-training-loss}
\end{align}
At inference time, it selects an anchor $x^a$ from the training distribution and predicts the output for the unseen input $x^\star$ by computing $\Delta x=x^\star-x^a$ and evaluating $\bar{h}_{\theta}(x^a,\Delta x)$.
However, this output-wise bilinear representation neither captures
dependencies across dimensions of the output latent space nor models multimodal distributions.

\paragraph{Conditional Generative Modeling.}
\label{conditional_generative_model}
In contrast to these limitations of bilinear transduction, conditional generative models are capable of modeling high-dimensional multimodal distributions.
Here, we focus on conditional denoising diffusion probabilistic
models (DDPMs)~\cite{ho2020denoisingdiffusionprobabilisticmodels}
with $y_0$-prediction.
We extend the formulation to flow matching in Appendix~\ref{sec:tgm-flow}.
Following the notation introduced earlier, the model learns a conditional distribution $p_\theta(y\mid x)$ that approximates the target distribution $p^{\mathrm{target}}(y\mid x)$. The model contains forward and reverse noise processes. Predictions are generated through iteratively sampling noise samples into clean samples that match the target conditional distribution.
\textbf{Forward Process.}
We sample a noisy output $y_t$ from a Gaussian distribution conditioned on the clean output $y_0$.
Given $y_0\sim p^{\mathrm{target}}(y\mid x)$, we have
\begin{equation}
\begin{aligned}
y_t &= \sqrt{\bar\alpha_t}y_0
+\sqrt{1-\bar\alpha_t}\varepsilon,
\quad \varepsilon\sim\mathcal{N}(0,I_m),\quad
q(y_t\mid y_0)
&=\mathcal{N}(\sqrt{\bar\alpha_t}y_0,
(1-\bar\alpha_t)I_m).
\end{aligned}
\label{eq:cfm_forward_path}
\end{equation}
where $t$ is noise time steps from $0$ to $T$, $\beta_t$ is the per-step noise variance, $\alpha_t=1-\beta_t$, and $\bar\alpha_t=\prod_{s=1}^{t}\alpha_s$, with $\bar\alpha_0=1$. The schedule is chosen so that $\bar\alpha_T\approx0$, making $y_T$ approximately standard Gaussian.
Marginalizing the joint conditional density $
p(y_t,y_0\mid x)
=q(y_t\mid y_0)\,p^{\mathrm{target}}(y_0\mid x)$ over $y_0$ yields the conditional density $p_t(y_t\mid x)$.
\textbf{Reverse Process.}
Given a condition $x$, sampling starts from $y_T\sim\mathcal{N}(0,I_m)$ and proceeds through $t=T,\ldots,1$, keeping $x$ fixed.
At each timestep, the denoising network predicts the clean output as $\hat y_0=D_\theta(y_t,t,x)$.
This estimate determines the mean of the reverse transition:
\begin{equation}
p_\theta(y_{t-1}\mid y_t,x)
=
\mathcal{N}\!\left(
\mu_\theta(y_t,t,x),\sigma_t^2 I_m
\right).
\label{eq:ddpm_reverse_process}
\end{equation}
The mean $\mu_\theta$ is computed from $y_t$ and $\hat y_0$ using the DDPM noise scheduler, which also determines the covariance $\sigma_t^2 I_m$.
The estimated $\hat{y}_0$ output is recomputed at each sampling timestep.
The network $D_\theta$ is trained by squared-error regression to $y_0$ using noisy samples from Eq.~\eqref{eq:cfm_forward_path}.
Although the learned conditional generative model $p_\theta(y\mid x)$ performs well for in-distribution condition, it usually fails to generalize to unseen conditions $x^\star$ outside the training support. In the following section, we explain how we realize TGM that leverages the transductive reparameterization to improve the generalization of conditional generative models to unseen conditions.

\section{Method}

\subsection{Transductive Generative Modeling}

In this section, we first introduce TGM algorithm. Then we discuss the structural assumptions underlying TGM and how TGM can be applied to different robotics tasks. 
\label{sec:transductive-generative-modeling}
\paragraph{Multi-output Bilinear Transduction.}
To apply bilinear transduction to DDPMs,
we first propose a multi-output bilinear transduction that shares the latent feature across the multivariate output dimensions. 
Unlike the output-wise formulation in
Eq.~\eqref{eq:bilinear-transduction}, which learns latent features
per output dimension, our formulation combines shared latent
features to produce the full output. This can be written as
\begin{equation}
    \bar{h}^{M}_{\theta}(x^a,\Delta x)
    =
    W\left(
        f_\theta(x^a)\odot g_\theta(\Delta x)
    \right),
    \label{eq:bilinear_element}
\end{equation}
where $\odot$ denotes elementwise multiplication and $W \in \mathbb{R}^{m\times r}$ is a learnable weight matrix, and $f_\theta$, $g_\theta$ map the input space to latent space $\mathbb{R}^r$.
Compared with Eq.~\eqref{eq:bilinear-transduction}, this replaces the per-output-dimension bilinear embeddings with $r$ latent product features shared across all output dimensions, which is more  training-efficient and can capture the interactions between output dimensions.
Appendix~\ref{sec:bilinear-expressivity} compares the correspondence and expressivity of these two formulations.

\paragraph{Transductive Parameterization.}
Using the notation in Sec.~\ref{conditional_generative_model}, $D_\theta(y_t,t,x)$ denotes the denoising network that predicts the clean output $y_0$ from the noisy output $y_t$, timestep $t$, and condition $x$.
Its ideal regression target is $D^{\mathrm{target}}(y_t, t, x)=\mathbb{E}[y_0\mid y_t,x]$.
For the Gaussian noising process, the ideal clean-output predictor satisfies
\begin{equation}
\begin{aligned}
D^{\mathrm{target}}(y_t, t, x)
&=\mathbb{E}[y_0\mid y_t,x]
=
\frac{
y_t+(1-\bar\alpha_t)
\left.\nabla_y\log p_t(y\mid x)\right|_{y=y_t}
}{
\sqrt{\bar\alpha_t}
}.
\end{aligned}
\label{eq:ddpm_y0_score}
\end{equation}
This equation holds at DDPM timesteps with $0<\bar\alpha_t<1$.
The learned denoiser $D_\theta$ approximates the target. 
Given a query input $x^\star$ and an anchor input $x^a$, the corresponding displacement is $\Delta x=x^\star-x^a$. For the conditional generative model introduced in Sec.~\ref{conditional_generative_model}, the log-conditional density $\log p_t(y_t\mid x^\star)$ at a DDPM timestep $t$ can be expanded around the anchor input $x^a$ to order $q$.
Then we apply $\nabla_{y}$, and substitute the result back into
Eq.~\eqref{eq:ddpm_y0_score} to obtain:
\begin{equation}
\resizebox{0.9\linewidth}{!}{$\displaystyle
D^{\mathrm{target}}(y_t, t, x^\star)
=
D^{\mathrm{target}}(y_t, t, x^a)
+
\sum_{i=1}^{q}
\frac{1}{i!}
\left.
\nabla_x^i D^{\mathrm{target}}(y_t, t, x)
\right|_{x=x^a}
\left[(\Delta x)^{\otimes i}\right] 
+
\mathcal{O}\!\left(\|\Delta x\|_2^{q+1}\right).
$}
\label{eq:velocity_taylor_higher_order}
\end{equation}
where $\nabla_x^i D^{\mathrm{target}}$ is the $i$th-order derivative of the ideal denoiser
with respect to the conditioning input $x$, evaluated at the anchor $x^a$. And $
(\Delta x)^{\otimes i}
=
{
\Delta x\otimes\cdots\otimes\Delta x
} 
$ for $i$ times, which
is the $i$-fold tensor product of $\Delta x$.

Each term couples an anchor-dependent derivative feature with a displacement-dependent feature,
providing the higher-order Taylor structure that can be approximated by the multi-output bilinear transduction in Eq. ~\eqref{eq:bilinear_element}, we approximate the ideal predictor with a learned transductive predictor:
\begin{equation}
\resizebox{0.9\linewidth}{!}{$\displaystyle
D^{\mathrm{target}}(y_t, t, x^\star) 
\approx
D_\theta(y_t,t,x^a)
+
\bar{h}_t^{M,\theta}(y_t,t,x^a,\Delta x)
=
D_\theta(y_t,t,x^a)
+
W
\left(
f_t^\theta(y_t,t,x^a)
\odot
g_t^\theta(\Delta x)
\right).
$}
\label{eq:bilinear_velocity_parameterization}
\end{equation}

\begin{figure}[t]
\centering
\begin{minipage}[t]{0.485\textwidth}
\vspace{0pt}
\captionsetup{hypcap=false,type=algorithm}
\algrenewcommand\algorithmicindent{1em}
\begin{algorithm}[H]
\caption{TGM-DDPM Training}
\label{alg:tgm-ddpm-x0-train}
\footnotesize
\renewcommand{\baselinestretch}{0.90}\selectfont
\raggedright
\begin{algorithmic}[1]
\Require Data $\mathcal D$; DDPM per-step noise variances
$\{\beta_t\}_{t=1}^{T}$; anchor weight $\lambda_a$
\State $\alpha_t\gets1-\beta_t$,
$\bar\alpha_t\gets\prod_{s=1}^{t}\alpha_s$
\For{each optimization step}
    \State Sample anchor $(x^a,y_0^a)$ and query
    $(x^\star,y_0^\star)$ from $\mathcal D$
    \State $\Delta x\gets x^\star-x^a$
    \State Sample timestep
    $t\sim\operatorname{Unif}\{1,\ldots,T\}$
    \State Sample $\varepsilon^a,\varepsilon^\star
    \overset{\mathrm{i.i.d.}}{\sim}\mathcal N(0,I)$
    \State Apply forward noise:
    $y_t^\star\gets\sqrt{\bar\alpha_t}y_0^\star
    +\sqrt{1-\bar\alpha_t}\varepsilon^\star$,
    $y_t^a\gets\sqrt{\bar\alpha_t}y_0^a
    +\sqrt{1-\bar\alpha_t}\varepsilon^a$
    \State Compute the anchor loss:
    \Statex \hspace{\algorithmicindent}$\displaystyle
    \mathcal L_a\gets
    \left\|
    D_\theta(y_t^a,t,x^a)-y_0^a
    \right\|_2^2$
    \State Compute the query loss with the transductive correction:
    \State $D_{t,q}^\theta\gets
    D_\theta(y_t^\star,t,x^a)$
    \Statex \Comment{anchor-conditioned prediction}
    \State $\bar{h}_{t,q}^{M,\theta}\gets W\!\left[
    f_t^\theta(y_t^\star,t,x^a)
    \odot g_t^\theta(\Delta x)\right]$
    \Statex \Comment{transductive correction}
    \State $\mathcal L_q\gets
    \left\|
    D_{t,q}^\theta+\bar{h}_{t,q}^{M,\theta}-y_0^\star
    \right\|_2^2$
    \State Update $\theta$ using
    $\mathcal L_q+\lambda_a\mathcal L_a$
\EndFor
\end{algorithmic}
\end{algorithm}
\end{minipage}\hfill
\begin{minipage}[t]{0.485\textwidth}
\vspace{0pt}
\captionsetup{hypcap=false,type=algorithm}
\algrenewcommand\algorithmicindent{1em}
\begin{algorithm}[H]
\caption{TGM-DDPM Inference}
\label{alg:tgm-ddpm-x0-sample}
\footnotesize
\renewcommand{\baselinestretch}{0.90}\selectfont
\raggedright
\begin{algorithmic}[1]
\Require Query $x^\star$; anchor pool $\mathcal X_{\mathcal D}$; trained
denoiser $D_\theta$ and transductive correction; DDPM per-step noise variances
$\{\beta_t\}_{t=1}^{T}$
\State $\alpha_t\gets1-\beta_t$,
$\bar\alpha_t\gets\prod_{s=1}^{t}\alpha_s$,
$\bar\alpha_0\gets1$
\State $x^a\gets\arg\min_{x\in\mathcal X_{\mathcal D}}d(x^\star,x)$;
$\Delta x\gets x^\star-x^a$
\State Sample $y_T\sim\mathcal N(0,I)$
\For{$t=T,\ldots,1$}
    \State $D_{t,q}^\theta\gets
    D_\theta(y_t,t,x^a)$
    \State $\bar h_{t,q}^{M,\theta}\gets W\!\left[
    f_t^\theta(y_t,t,x^a)\odot g_t^\theta(\Delta x)\right]$
    \State $\hat y_0^\star\gets
    D_{t,q}^\theta+\bar h_{t,q}^{M,\theta}$
    \State $\mu_t\gets
    \frac{\sqrt{\bar\alpha_{t-1}}\beta_t}{1-\bar\alpha_t}
    \hat y_0^\star
    +\frac{\sqrt{\alpha_t}(1-\bar\alpha_{t-1})}
    {1-\bar\alpha_t}y_t$
    \State $\sigma_t \gets
\sqrt{\frac{\beta_t(1-\bar\alpha_{t-1})}
{1-\bar\alpha_t}}$
    \If{$t>1$}
        \State Sample noise $z\sim\mathcal N(0,I)$
        \State $y_{t-1}\gets\mu_t+\sigma_t z$
    \Else
        \State $y_0\gets\mu_t$
    \EndIf
\EndFor
\State \Return $y_0$
\end{algorithmic}
\end{algorithm}
\end{minipage}
\end{figure}

\paragraph{Training Phase.} Algorithm~\ref{alg:tgm-ddpm-x0-train} summarizes the training procedure.
Using Eq.~\eqref{eq:bilinear_velocity_parameterization}, we jointly train the denoiser $D_\theta$ and the transductive correction to predict $\hat{y}_0$.
At each iteration, we uniformly sample an anchor-query pair from the training data and a timestep $t$ uniformly from $1$ to $T$.
We add independent Gaussian noise to the anchor and query
outputs using the DDPM noise schedule at timestep $t$.
The anchor loss $\mathcal L_a$ trains
$D_\theta(y_t^a,t,x^a)$ to recover the clean anchor output $y_0^a$.
For the query loss $\mathcal L_q$, we apply the denoiser to
the noisy query output $y_t^\star$ while conditioning on
the anchor $x^a$, then add the transductive correction.
We compare this corrected prediction with the clean query
output $y_0^\star$.
Both losses use mean squared error, and we minimize
$\mathcal L_q+\lambda_a\mathcal L_a$, where $\lambda_a$
controls the weight of the anchor loss.

\paragraph{Inference Phase.}

Algorithm~\ref{alg:tgm-ddpm-x0-sample} summarizes the inference
procedure. Given an unseen condition $x^\star$, we select an
anchor $x^a$ from the training anchor pool and compute $\Delta x$. Note that the specific anchor selection mechanism we use, i.e., the nearest neighbor on line 2, is a heuristic and does not guarantee that the resulting displacement lies within the training displacement support, even when $x^\star$ is delta-representable.
The anchor and displacement remain fixed throughout generation.
Starting from $y_T\sim\mathcal N(0,I_m)$, we perform the reverse
process for $t=T,\ldots,1$.
At each timestep, we evaluate $D_\theta(y_t,t,x^a)$ and add
the transductive correction to obtain the clean-output
estimate $\hat y_0^\star$.
This estimate determines the mean $\mu_t$ of the Gaussian
denoising sampling, while the DDPM noise schedule determines
its variance.
For $t>1$, we sample $y_{t-1}$ from this transition and use it
as the noisy input at the next timestep.
At $t=1$, we return the transition mean as the final output
$y_0$, without adding noise. The TGM-Flow formulation is provided in Appendix~\ref{sec:tgm-flow}.

\subsection{TGM Taylor Interpretation and Structural Assumptions}

\label{sec:tgm-assumptions}

We now provide a Taylor interpretation of the transductive
parameterization and discuss how this informs the structural assumptions underlying TGM. 

We interpret the transductive correction in
Eq.~\eqref{eq:bilinear_velocity_parameterization} using the Taylor
expansion in Eq.~\eqref{eq:velocity_taylor_higher_order}.
For fixed $y_t$ and $t$, each Taylor correction term couples
an anchor-dependent derivative coefficient with $(\Delta x)^{\otimes i}$,
the $i$-fold tensor product of the displacement $\Delta x$.
This separation motivates the learned features
$f_t^\theta(y_t,t,x^a)$ and $g_t^\theta(\Delta x)$, whose
products are combined by $W$ across output dimensions.
\citet{pfrommer2022tasil} also show that incorporating higher-order Taylor
information into policy learning can improve robustness
in imitation learning.
In TGM, the anchor-displacement structure of the Taylor
expansion is implicitly captured by a bilinear correction
learned from anchor-query pairs, without explicit derivative
supervision. This Taylor interpretation also highlights the following assumptions

\textbf{Local regularity.}
For fixed $y_t$ and $t$, we assume that the ideal denoiser
$D^{\mathrm{target}}(y_t, t, x)$ has continuous, bounded
derivatives with respect to $x$ up to order $q+1$ near the
line segment connecting $x^a$ and $x^\star$.
These conditions justify the $q$th-order Taylor expansion
in Eq.~\eqref{eq:velocity_taylor_higher_order}.
\textbf{Rank sufficiency.}
We assume that $r$ shared latent product features are
sufficient to accurately approximate the denoising correction
in Eq.~\eqref{eq:bilinear_velocity_parameterization}.
\textbf{Euclidean Space.}
When the displacement 
 $\Delta x=x^\star-x^a$ is added to the anchor, the new point is still in the space. Note that this property might not hold in arbitrary manifolds.
\textbf{Marginal support.}
The delta-representability condition in Sec.~\ref{setup}: the selected anchor and its displacement to the query lie within their respective training marginal supports, although their combination may be unseen.

These conditions justify the Taylor expansion underlying TGM
but may not hold strictly in practical tasks.
Even when they are not fully satisfied, the learned bilinear
correction may still provide a useful approximation,
whose practical effectiveness we assess through TGM's
empirical performance. 
In Sec.~\ref{sec:TGM-imitation-learning}, we further discuss
how to adapt TGM to contact-rich tasks with discontinuous
state-to-action mappings and how to construct suitable
conditioning representations from visual observations.

\vspace{-3mm}

\subsection{TGM for Imitation Learning with Unseen Conditions}

\label{sec:TGM-imitation-learning}

In this section, we describe how TGM can be applied to imitation learning under unseen conditions in robotic settings. 
 We consider a dataset of expert
demonstrations $\mathcal{D}=\{(\tau_i,g_i)\}_{i=1}^{B}$, where
$\tau_i=\{(s_\ell,a_\ell)\}_{\ell=1}^{L_i}$ is a trajectory and $g_i$ is
its target goal. 
From each trajectory, we extract conditioning-output pairs
$(x,y)$. For single step policy learning,
$(x,y)=((s_\ell,g_i),a_\ell)$. More generally,
$x=(s_{\ell-H+1:\ell},g_i)$ may contain a window of $H$ states, and
$y=a_{\ell:\ell+K-1}$ may contain a horizon of $K$ actions. 
During training, we uniformly sample two state-goal conditioning inputs $x^a,x^\star\in\mathcal{X}$ from the different demonstration trajectories at same time steps and compute their displacement $\Delta x=x^\star-x^a$.
At test time, we retrieve an anchor trajectory based on state-goal similarity
and transduce the selected anchor point to generate an action for the unseen conditions.

\begin{figure}[H]
  \centering
  \begin{minipage}{0.75\linewidth}
    \centering
    \captionsetup{skip=5pt}
    \includegraphics[width=\linewidth]{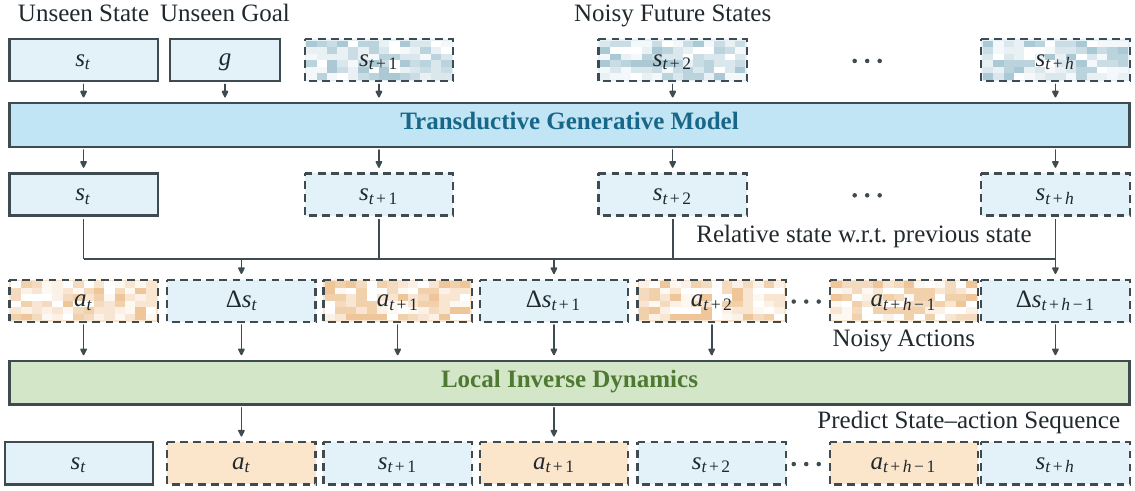}
    \caption{\small TGM predicts states conditioned on an unseen state and goal. Local inverse dynamics maps relative state transitions to actions.}
    \label{fig:tgm-local-inverse-dynamics}
  \end{minipage}
\end{figure}

\paragraph{TGM with Discontinuities.}
Building on the analysis in Sec.~\ref{sec:tgm-assumptions}, this direct policy-learning formulation would require the additional assumption that the conditional mapping is sufficiently smooth and continuous, allowing the Taylor-structured parameterization to estimate output changes transduced by local displacements in the conditioning space. However, this assumption may be violated in contact-rich robotic manipulation tasks, where contact can introduce discontinuities in the state-to-action mapping. To address this challenge, inspired by Decision Diffuser~\cite{ajay2023conditionalgenerativemodelingneed}, we perform Transductive Conditional Generative Modeling in the state space to predict the next state conditioned on current state, which often holds the smoothness assumption. We then infer the corresponding actions using a learned local inverse-dynamics model, which takes the current state as the reference origin and maps the predicted relative state transition to the action required to realize it. Thereby avoiding direct transduction over a potentially discontinuous policy mapping. This formulation provides a more general framework that can be applied to TGM in various robotic tasks, including contact-rich tasks with discontinuous state-to-action mappings.
\paragraph{TGM with Image Conditions.}
\label{sec:tgm-image-keypoints}
For high-dimensional unstructured inputs such as images, TGM
assumes a conditional representation whose differences reflect task-relevant
changes, following the Euclidean Space assumption
in Sec.~\ref{sec:tgm-assumptions}. To construct such a representation, we propose using 
keypoints to encode task-relevant objects and goals. 
We train a U-Net keypoint predictor using cross-entropy loss
with Gaussian heatmap targets centered at the ground-truth
locations of task-defined keypoints.  We obtain keypoint coordinates from the
predicted heatmaps via soft-argmax and concatenate them with robot
proprioception to form the TGM policy condition
$x_\ell=[\hat{k}_\ell,p_\ell]$, where $\hat{k}_\ell$ denotes the
predicted keypoint coordinates and $p_\ell$ denotes the
robot proprioception. 
At inference time, given an image observation, we construct
$x_\ell$ from the learned keypoint predictor and robot proprioception.
TGM then retrieves a demonstration anchor $x^a$ and uses the
displacement $\Delta x=x_\ell-x^a$ to condition the bilinear
correction for action generation.

\suppressfloats[t]
\begin{figure*}[t]
  \centering
  \captionsetup[subfigure]{font=scriptsize,skip=2pt}
  \begin{subfigure}[b]{0.16\textwidth}
    \includegraphics[width=\linewidth]{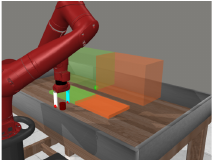}
    \caption{Reach / Push}
  \end{subfigure}\hfill
  \begin{subfigure}[b]{0.16\textwidth}
    \includegraphics[width=\linewidth]{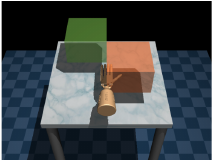}
    \caption{Adroit}
  \end{subfigure}\hfill
  \begin{subfigure}[b]{0.16\textwidth}
    \includegraphics[width=\linewidth]{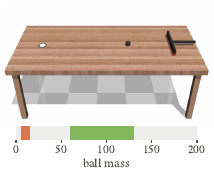}
    \caption{Slider}
  \end{subfigure}\hfill
  \begin{subfigure}[b]{0.16\textwidth}
    \includegraphics[width=\linewidth]{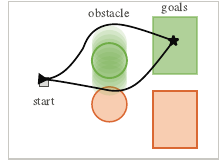}
    \caption{Dubins}
  \end{subfigure}\hfill
  \begin{subfigure}[b]{0.16\textwidth}
    \includegraphics[width=\linewidth]{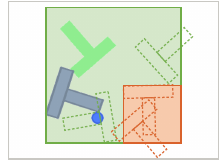}
    \caption{PushT}
  \end{subfigure}
  \caption{\small (a)--(e) Training conditions in green, out-of-support conditions in orange.}

  \label{fig:eval_domains}
  
\end{figure*}
\begin{table*}[t]
\centering
\caption{\small OOS final distance to the goal across Bilinear Transduction Benchmark manipulation tasks {and Puck task}. Entries report means with standard deviations in subscripts. }
\label{tab:manipulation_results}
\renewcommand{\arraystretch}{1.30}
\setlength{\tabcolsep}{8pt}
\resizebox{\textwidth}{!}{%
\begin{tabular}{lcccccccc}
\toprule
\multicolumn{1}{c}{\raisebox{0.5em}{\textbf{Task}}}
& \raisebox{0.5em}{\textbf{Expert$^{\dagger}$}}
& \shortstack{\textbf{Bilinear}\\\textbf{Transduction}$^{\dagger}$}
& \raisebox{0.5em}{\textbf{SP-FM}}
& \shortstack{\textbf{Conditional}\\\textbf{DDPM}}
& \raisebox{0.5em}{\textbf{TGM-Flow}}
& \raisebox{0.5em}{\textbf{TGM-DDPM}}
& \shortstack{\textbf{TGM-Flow}\\\textbf{(Image)}}
& \shortstack{\textbf{TGM-DDPM}\\\textbf{(Image)}} \\
\hline

Reach
& \resultmeanstd{0.006}{0.008}
& \resultmeanstd{\mathbf{0.007}}{0.006}
& \resultmeanstd{0.010}{0.010}
& \resultmeanstd{0.131}{0.104}
& \resultmeanstd{\mathbf{0.007}}{0.007}
& \resultmeanstd{\mathbf{0.007}}{0.007}
& \resultmeanstd{0.020}{0.024}
& \resultmeanstd{0.016}{0.014} \\

Push
& \resultmeanstd{0.012}{0.001}
& \resultmeanstd{0.022}{0.016}
& \resultmeanstd{0.186}{0.131}
& \resultmeanstd{0.081}{0.104}
& \resultmeanstd{0.015}{0.005}
& \resultmeanstd{\mathbf{0.014}}{0.003}
& \resultmeanstd{0.026}{0.017}
& \resultmeanstd{0.023}{0.014} \\

Slider
& \resultmeanstd{0.105}{0.066}
& \resultmeanstd{0.163}{0.126}
& \resultmeanstd{0.488}{0.377}
& \resultmeanstd{0.738}{0.315}
& \resultmeanstd{0.070}{0.044}
& \resultmeanstd{\mathbf{0.047}}{0.055}
& --
& -- \\

Adroit
& \resultmeanstd{0.035}{0.015}
& \resultmeanstd{0.198}{0.255}
& \resultmeanstd{0.261}{0.407}
& \resultmeanstd{0.246}{0.169}
& \resultmeanstd{0.062}{0.029}
& \resultmeanstd{\mathbf{0.054}}{0.030}
& \resultmeanstd{0.125}{0.072}
& \resultmeanstd{0.082}{0.063} \\

{Puck}
& {\resultmeanstd{0.009}{0.005}}
& {\resultmeanstd{0.013}{0.016}}
& {\resultmeanstd{0.033}{0.035}}
& {\resultmeanstd{0.067}{0.066}}
& {\resultmeanstd{\mathbf{0.008}}{0.006}}
& {\resultmeanstd{0.013}{0.010}}
& {\resultmeanstd{0.019}{0.015}}
& {\resultmeanstd{0.018}{0.010}} \\
\bottomrule
\end{tabular}%
}

\end{table*}

\section{Empirical Studies}

Our empirical evaluation aims to answer the following questions: (1) Does TGM generalize better than the bilinear transduction method~\cite{2023-netanyahu-agrawal-Learning-to-Extrapolate-A-Transductive-Approach}? (2) How effectively does TGM model and generalize to datasets with multimodal distributions? (3) How does TGM help improve generalization when the underlying policy exhibits discontinuous action mappings? (4) Can TGM generalize to unseen conditions using visual observations?

\subsection{Baselines}
To answer these questions, we compare TGM with several baseline methods, the Bilinear Transduction method~\cite{2023-netanyahu-agrawal-Learning-to-Extrapolate-A-Transductive-Approach}, Shortest-Path Flow Matching (SP-FM)~\cite{rubbi2026shortestpathflowmatchingmixtureconditioned}, and Conditional DDPM in both simulation and real-world robotics tasks with unseen conditions.
Bilinear Transduction is a baseline for learning predictors that generalize to unseen conditions and provides open-source implementations and datasets for four robotic manipulation tasks. SP-FM learns a condition-dependent Gaussian-mixture base distribution and a conditional flow field. We adapt SP-FM to condition on robot observations and predict actions. Conditional DDPM follows the Diffusion Policy formulation~\cite{chi2025diffusionpolicy} when it predicts actions directly from observations. It follows the Decision Diffuser formulation~\cite{ajay2023conditionalgenerativemodelingneed} when it predicts future states and uses the learned inverse-dynamics model to recover actions.
We use state-based observations by default and explicitly specify when image-based inputs are used.
For a fair comparison, all methods use the same observation and action representations, matched network backbones unless otherwise specified: MLPs for single-step action prediction and U-Nets for action-chunk prediction. All generative models use 10 sampling steps as denoising steps for DDPM and explicit Euler integration steps for flow-based methods.

\subsection{Experimental Results}

\paragraph{Bilinear Transduction Benchmark.}
The open-source Bilinear Transduction benchmark released by \citet{2023-netanyahu-agrawal-Learning-to-Extrapolate-A-Transductive-Approach} comprises four robotic manipulation tasks: Reach, Push, Slider, and Adroit. Reach and Push evaluate extrapolation to OOS goals adapted from the Meta-World Benchmark~\cite{pmlr-v100-yu20a}. For Reach, training goals are sampled from the green region, \([0,0.4]\times[0.7,0.9]\times[0.05,0.3]\), and OOS goals from the orange region, \([-0.4,0]\times[0.7,0.9]\times[0.05,0.3]\). For Push, the corresponding training regions are \([0,0.3]\times[0.5,0.7]\times\{0.01\}\) and test regions are \([-0.3,0]\times[0.5,0.7]\times\{0.01\}\). The Adroit task extends OOS goals evaluation to high-dimensional state in $\mathbb{R}^{39}$ and action spaces $\mathbb{R}^{30}$. Slider instead assesses extrapolation to OOS dynamics by conditioning the model on unseen ball masses. Specifically, the model is trained on masses in \([60,130]\) kg and evaluated on the disjoint range \([5,15]\) kg, which induces different contact dynamics. In Slider, the ball's size remains unchanged as its mass varies, so the mass condition cannot be inferred from image alone. To enable image-based evaluation under OOS mass conditions, we introduce Puck, a task similar to Slider in which the puck's height varies with its mass, providing a visual cue to the mass condition. Policies are trained on puck masses in \([15,50]\)\,kg and evaluated on the OOS ranges \([12,15)\cup(50,55]\)\,kg.

We evaluate TGM on these tasks using the same dataset and simulation protocols established in the Bilinear Transduction benchmark. Table~\ref{tab:manipulation_results} reports the mean and standard deviation over three training seeds and evaluation samples, where each seed is evaluated on the 50 OOS goal samples. The ID results are reported in Appendix~\ref{sec:manipulation-id}. The Expert$^{\dagger}$ and Bilinear Transduction$^{\dagger}$ results for Reach, Push, Slider, and Adroit are taken from Table~5 in the appendix of Netanyahu et~al.~\cite{2023-netanyahu-agrawal-Learning-to-Extrapolate-A-Transductive-Approach}. For Puck, expert evaluates the data-collection controller on OOS masses. Bilinear Transduction results are obtained using reimplementation. TGM achieves lower mean final distance on Push, Slider, Adroit and Puck than the Bilinear Transduction results. For SP-FM, it demonstrates strong performance on unseen-condition population generation. However, Bilinear Transduction Benchmark requires extrapolation through training and test ranges. Additionally, each continuous observation is paired with a single demonstrated action, reducing within-condition optimal transport to a single source–target pairing. These differences may limit the transfer of SP-FM’s advantages to OOS policy learning. The image-based results in Table~\ref{tab:manipulation_results} further demonstrate that TGM can generalize to OOS conditions from high-dimensional visual observations using learned keypoint representations, with prediction heatmaps in Appendix~\ref{sec:keypoint-heatmaps} and keypoint predictor architectures in Appendix~\ref{sec:model-architectures}.
These results show the benefit of transductive generative modeling on the more challenging OOS tasks in this benchmark.

\begin{table}[H]
\centering
\caption{\small Dubins: ID Performance and OOS Performance Across Obstacle Positions. Entries report means with standard deviations in subscripts.}
\label{tab:dubins_results}
\label{tab:dubins_obstacle_sweep}
\footnotesize
\setlength{\tabcolsep}{2pt}
\resizebox{\textwidth}{!}{%
\begin{tabular}{@{}lcccccccccccc@{}}
\toprule
 & \multicolumn{2}{c}{ID} & \multicolumn{10}{c}{OOS} \\
\cmidrule(lr){2-3} \cmidrule(lr){4-13}
 & \multicolumn{2}{c}{$o_y=0.5$} & \multicolumn{2}{c}{$o_y=-0.1$} & \multicolumn{2}{c}{$o_y=-0.2$} & \multicolumn{2}{c}{$o_y=-0.3$} & \multicolumn{2}{c}{$o_y=-0.4$} & \multicolumn{2}{c}{$o_y=-0.5$} \\
\cmidrule(lr){2-3} \cmidrule(lr){4-5} \cmidrule(lr){6-7} \cmidrule(lr){8-9} \cmidrule(lr){10-11} \cmidrule(lr){12-13}
Method & Dist. $\downarrow$ & Coll. $\downarrow$ & Dist. $\downarrow$ & Coll. $\downarrow$ & Dist. $\downarrow$ & Coll. $\downarrow$ & Dist. $\downarrow$ & Coll. $\downarrow$ & Dist. $\downarrow$ & Coll. $\downarrow$ & Dist. $\downarrow$ & Coll. $\downarrow$ \\
\midrule
Bilinear Transduction & \resultmeanstd{0.202}{0.386} & $0.8\%$ & \resultmeanstd{0.907}{0.973} & $5.8\%$ & \resultmeanstd{0.917}{1.135} & $5.0\%$ & \resultmeanstd{0.757}{1.152} & $0.8\%$ & \resultmeanstd{0.561}{0.825} & $1.7\%$ & \resultmeanstd{0.568}{0.727} & $3.3\%$ \\
SP-FM & \resultmeanstd{\mathbf{0.091}}{0.005} & $\mathbf{0.0\%}$ & \resultmeanstd{1.326}{1.232} & $25.8\%$ & \resultmeanstd{1.381}{1.166} & $33.3\%$ & \resultmeanstd{1.362}{1.103} & $34.2\%$ & \resultmeanstd{1.558}{1.104} & $34.2\%$ & \resultmeanstd{1.810}{1.140} & $30.8\%$ \\
Conditional DDPM & \resultmeanstd{0.092}{0.005} & $\mathbf{0.0\%}$ & \resultmeanstd{0.962}{1.015} & $31.7\%$ & \resultmeanstd{1.047}{1.003} & $33.3\%$ & \resultmeanstd{0.969}{1.043} & $24.2\%$ & \resultmeanstd{0.995}{1.038} & $27.5\%$ & \resultmeanstd{1.013}{1.140} & $25.0\%$ \\
\midrule
TGM-Flow & \resultmeanstd{0.098}{0.045} & $\mathbf{0.0\%}$ & \resultmeanstd{0.456}{0.529} & $2.5\%$ & \resultmeanstd{0.462}{0.624} & $1.7\%$ & \resultmeanstd{\mathbf{0.328}}{0.549} & $1.7\%$ & \resultmeanstd{0.430}{0.707} & $1.7\%$ & \resultmeanstd{0.739}{0.934} & $2.5\%$ \\
TGM-DDPM & \resultmeanstd{0.097}{0.021} & $\mathbf{0.0\%}$ & \resultmeanstd{\mathbf{0.387}}{0.320} & $1.7\%$ & \resultmeanstd{0.468}{0.693} & $2.5\%$ & \resultmeanstd{0.441}{0.685} & $\mathbf{0.0\%}$ & {\resultmeanstd{\mathbf{0.324}}{0.429}} & $\mathbf{0.0\%}$ & \resultmeanstd{\mathbf{0.328}}{0.439} & $\mathbf{0.0\%}$ \\
{TGM-Flow (Image)} & {\resultmeanstd{\mathbf{0.091}}{0.005}} & {$\mathbf{0.0\%}$} & {\resultmeanstd{0.421}{0.441}} & {$\mathbf{0.0\%}$} & {\resultmeanstd{\mathbf{0.426}}{0.666}} & {$\mathbf{0.0\%}$} & {\resultmeanstd{0.378}{0.756}} & {$\mathbf{0.0\%}$} & {\resultmeanstd{0.418}{0.812}} & {$\mathbf{0.0\%}$} & {\resultmeanstd{0.682}{1.125}} & {$\mathbf{0.0\%}$} \\
{TGM-DDPM (Image)} & {\resultmeanstd{\mathbf{0.091}}{0.005}} & {$\mathbf{0.0\%}$} & {\resultmeanstd{0.393}{0.247}} & {$\mathbf{0.0\%}$} & {\resultmeanstd{0.427}{0.458}} & {$\mathbf{0.8\%}$} & {\resultmeanstd{0.366}{0.498}} & {$\mathbf{0.0\%}$} & {\resultmeanstd{0.327}{0.432}} & {$1.7\%$} & {\resultmeanstd{0.400}{0.579}} & {$0.8\%$} \\
\bottomrule
\end{tabular}%
}
\end{table}

\paragraph{Task with Multimodal Policy (Dubins Car).}
To answer the second question, we consider the Dubins car obstacle-avoidance task, in which the model predicts the linear velocity $v \in \mathbb{R}^1$ and angular velocity $\omega \in \mathbb{R}^1$ conditioned on  Dubins car states $x =[p_x, p_y, \theta] \in \mathbb{R}^3$, goal position $x_g = [p_{gx}, p_{gy}]\in \mathbb{R}^2$ and obstacles $o_y \in \mathbb{R}^1$. Multimodality arises when passing on either side of an obstacle results in collision-free paths of similar lengths given the same state and goal. 
We evaluate the model under a joint OOS shift in both goal and obstacle positions, measuring final distance to the goal and collision rate with the obstacle. We split the 3,390 demonstrations into 3,053 training trajectories and 337 validation trajectories. Training goals lie within \([1.0,2.0]\times[0.2,1.5]\), with obstacle \(y\)-coordinates in \(\{0.0,0.1,\ldots,0.9\}\), whereas OOS test goals lie within \([1.0,2.0]\times[-1.5,-0.2]\), with the obstacle \(y\)-coordinate varied over \(\{-0.1,-0.2,\ldots,-0.5\}\). In the Dubins Car task, we apply a soft clamp to \(\Delta x\) for Bilinear Transduction and both TGM variants to better satisfy the marginal-support assumption in Sec. \ref{sec:tgm-assumptions}. The clamp thresholds are based on the range of training displacements..

Table~\ref{tab:dubins_results} reports the mean and standard deviation of final distance across four training seeds, each evaluated on 30 ID and 30 OOS episodes.
We further evaluate the OOS performance of TGM at $o_y=-0.5$ on two subsets of OOS trajectories: (1) Delta-representable trajectories, which contain only displacements within the training marginal support, and (2) Out-of-Delta-representable Support (OODS) trajectories, which involve out-of-support displacements, either due to goals outside the training displacement support or as a result of rollout into states requiring unsupported displacements. The number of delta-representable trajectories varies across methods, as the displacements encountered depend on the rollouts generated by each method. The numbers of delta-representable trajectories are 55, 19, and 42 out of 120 OOS test trials for bilinear transduction, TGM-Flow, and TGM-DDPM, respectively.  As shown in Table~\ref{tab:dubins_delta_coverage} in Appendix~\ref{sec:dubins-pooled-oos}, TGM achieves accuracy on delta-representable trajectories comparable to that on ID trajectories while outperforming bilinear transduction. These results suggest that TGM more effectively models multimodal distributions and generalizes to unseen conditions, particularly within the delta-representable range.

\begin{table}[H]

\centering
\captionsetup{font=footnotesize}
\begin{minipage}[t]{0.6\columnwidth}
\vspace{0pt}
\centering
\caption{\footnotesize PushT: ID vs. OOS goals. Entries report means with standard deviations in subscripts.}
\label{tab:pusht_results}
\scriptsize
\setlength{\tabcolsep}{1.5pt}
\resizebox{\linewidth}{!}{%
\begin{tabular}{@{}lcccc@{}}
\toprule
& \multicolumn{2}{c}{ID} & \multicolumn{2}{c}{OOS} \\
\cmidrule(lr){2-3} \cmidrule(lr){4-5}
Method & Dist. (px) $\downarrow$ & $\theta$ err. (rad) $\downarrow$
       & Dist. (px) $\downarrow$ & $\theta$ err. (rad) $\downarrow$ \\
\midrule
Bilinear Transduction
& \resultmeanstd{25.91}{28.28} & \resultmeanstd{0.414}{0.710}
& \resultmeanstd{20.92}{25.05} & \resultmeanstd{0.356}{0.717} \\
SP-FM
& \resultmeanstd{25.45}{32.57} & \resultmeanstd{0.255}{0.373}
& \resultmeanstd{55.91}{75.89} & \resultmeanstd{0.307}{0.395} \\
Conditional DDPM
& \resultmeanstd{20.41}{34.89} & \resultmeanstd{0.162}{0.439}
& \resultmeanstd{55.28}{65.62} & \resultmeanstd{0.508}{0.761} \\
\midrule
TGM-Flow
& \resultmeanstd{11.23}{10.05} & \resultmeanstd{0.088}{0.151}
& \resultmeanstd{9.75}{7.58} & \resultmeanstd{0.058}{0.072} \\
TGM-DDPM
& \resultmeanstd{\mathbf{8.89}}{10.24} & \resultmeanstd{\mathbf{0.036}}{0.047}
& \resultmeanstd{\mathbf{6.48}}{6.56} & \resultmeanstd{\mathbf{0.038}}{0.047} \\
{TGM-Flow (Image)} & {\resultmeanstd{8.96}{8.20}} & {\resultmeanstd{0.085}{0.182}} & {\resultmeanstd{8.34}{6.96}} & {\resultmeanstd{0.067}{0.070}} \\
{TGM-DDPM (Image)} & {\resultmeanstd{14.08}{24.42}} & {\resultmeanstd{0.098}{0.383}} & {\resultmeanstd{8.55}{5.47}} & {\resultmeanstd{0.053}{0.038}} \\
\bottomrule
\end{tabular}%
}
\end{minipage}\hfill

\end{table}
\paragraph{Task with Discontinuity and Contact (PushT).}
As discussed in Sec.~\ref{sec:TGM-imitation-learning}, TGM can be applied to state prediction in discontinuous and contact-rich settings. We evaluate this capability on the PushT task, where the policy determines the pusher contact point $p_c \in \mathbb{R}^2$ and pushing direction $p_d\in \mathbb{R}^2$ conditioned on the current pose  $x =[p_x, p_y, \theta] \in \mathbb{R}^3$ and goal poses  $x_g =[p_{gx}, p_{gy}, \theta_{g}] \in \mathbb{R}^3$ of the T-shaped object. The direct state-to-action mapping can be discontinuous because of contact dynamics and abrupt changes in the required pusher position. To obtain a smoother prediction target, TGM and all baselines instead predict an 8-step state-transition chunk conditioned on the current state and goal. The predicted transitions are converted into actions using a shared local inverse-dynamics model implemented as a 4-step conditional DDPM with 100 denoising steps, and the first 4 predicted action chunks are executed before the policy replans. This design holds across all methods in Table~\ref{tab:pusht_results}.

We partition demonstrations according to the target T object's position
$(p_{gx},p_{gy})$ in pixel coordinates. Goals for which both coordinates exceed
280 pixels are held out from training.
We split the 180 demonstrations into 160 training trajectories and 20 validation trajectories. Each method is trained with three seeds and evaluated on 20 ID and 20 OOS episodes per seed. Table~\ref{tab:pusht_results} reports the final pixel distance and angular error in radians. Final PushT rollout states are visualized in Appendix~\ref{sec:pusht-final-states} (Fig.~\ref{fig:pusht_oos_final}). TGM achieved better results in both ID and OOS Goals. By adapting TGM to next-state prediction with learned inverse dynamics, this experiment demonstrates how TGM can improve generalization in contact-rich settings with discontinuous state-to-action mappings.

\paragraph{Task in Real-World (Kinova Pick-and-Place).}
\label{sec:kinova-pick-place}
Following the simulation-based evaluations, we assess TGM in a real-world pick-and-place task, in which a robotic arm picks up an object and places it into a bowl. We first compare TGM and the baselines in Isaac Sim using policies trained on Real-world demonstrations, then evaluate the TGM on the physical robot.

\begin{figure}[htbp]
    \centering
    \begin{subfigure}[t]{0.33\linewidth}
        \centering
        \includegraphics[width=\linewidth]{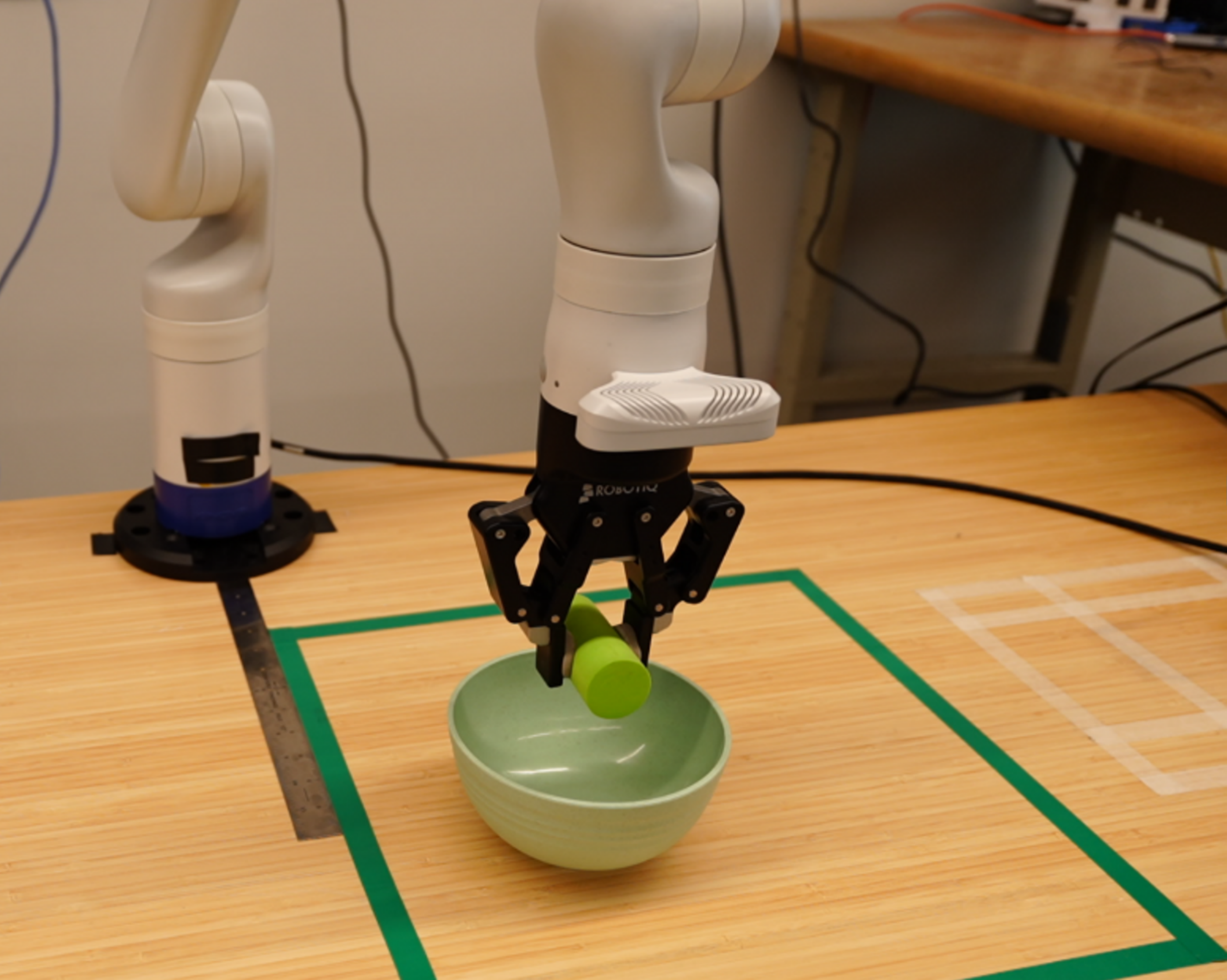}
        \caption{Physical robot.}
        \label{fig:kinova-real-to-sim}
    \end{subfigure}\hspace{0.02625\linewidth}
    \begin{subfigure}[t]{0.39375\linewidth}
        \centering
        \includegraphics[width=\linewidth]{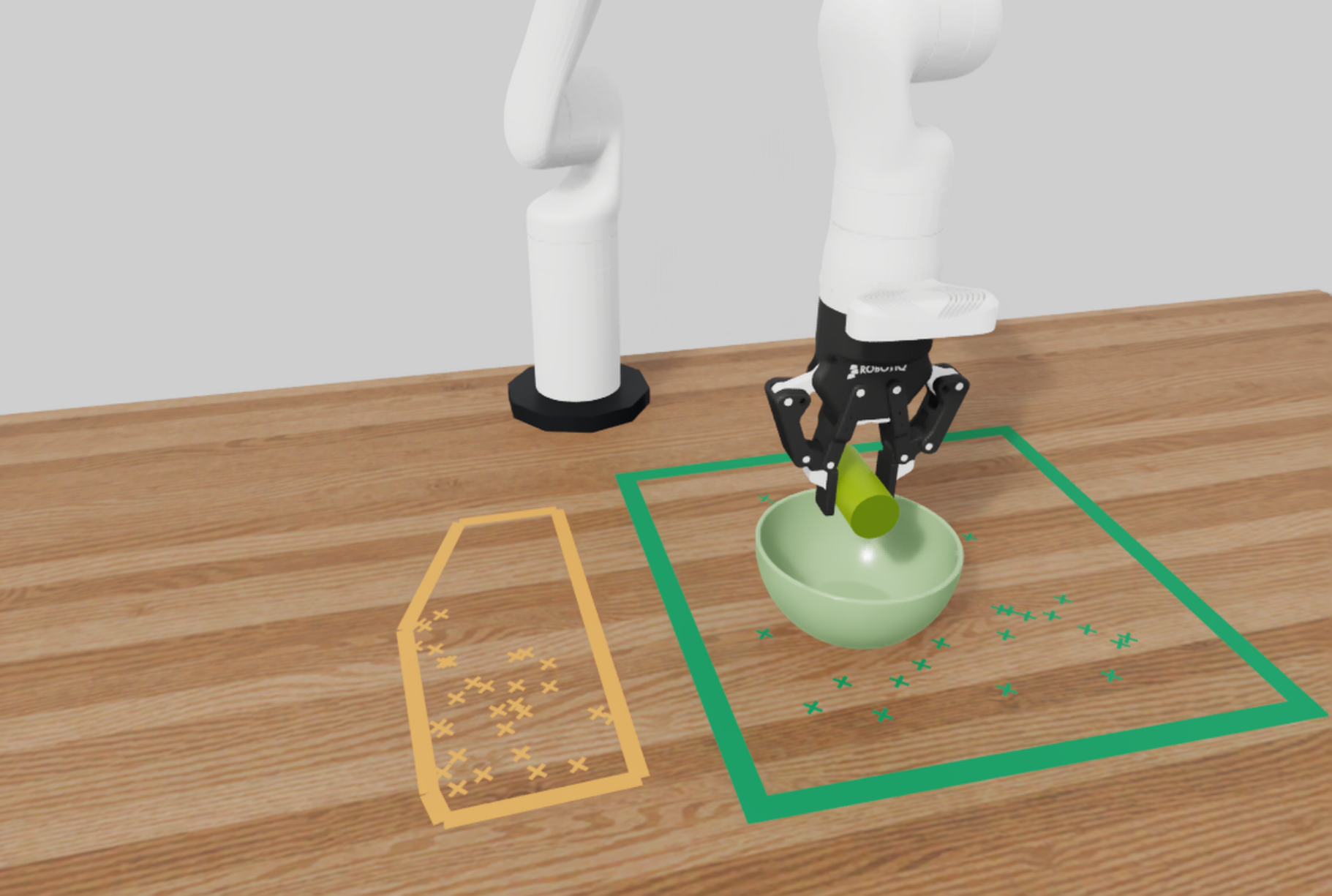}
        \caption{ID and OOS placement goals.}
        \label{fig:kinova-training-test}
    \end{subfigure}
    \caption{Kinova pick-and-place evaluation. (a) The physical setup of Kinova Robot. (b) The green region contains the ID goals used for demonstration collection; the yellow region contains the OOS goals. Crosses indicate goal positions.}
    \label{fig:kinova-setup}
\end{figure}

\begin{table}[htbp]
\centering
\caption{Kinova pick-and-place results in Isaac Sim and on the physical robot. Entries report means with standard deviations in subscripts.}
\label{tab:real_world_main_results}
\label{tab:kinova_physical_ee_error}
\footnotesize
\setlength{\tabcolsep}{3pt}
\renewcommand{\arraystretch}{1}
\begin{tabular}{@{}lcccccc@{}}
\toprule
& \multicolumn{2}{c}{Simulation ID} & \multicolumn{2}{c}{Simulation OOS} & \multicolumn{2}{c}{Real-World OOS} \\
\cmidrule(lr){2-3} \cmidrule(lr){4-5} \cmidrule(lr){6-7}
Method & Success $\uparrow$ & \shortstack{Object dist.(cm) $\downarrow$}
& Success $\uparrow$ & \shortstack{Object dist.(cm) $\downarrow$}
& \shortstack{success $\uparrow$} & \shortstack{EE error(cm) $\downarrow$} \\
\midrule
Bilinear Transduction & 100\% & \resultmeanstd{0.541}{0.465} & 72.2\% & \resultmeanstd{6.822}{9.307} & -- & -- \\
SP-FM & 87.8\% & \resultmeanstd{3.661}{9.908} & 0\% & \resultmeanstd{20.875}{8.121} & -- & -- \\
Conditional DDPM & 100\% & \resultmeanstd{0.436}{0.333} & 0\% & \resultmeanstd{21.243}{3.444} & -- & -- \\
\midrule
TGM-Flow (2 steps) & 100\% & \resultmeanstd{0.307}{0.299} & {100\%} & \resultmeanstd{\mathbf{0.393}}{0.441} & 100\% (30/30) & \resultmeanstd{\mathbf{0.834}}{0.453} \\
TGM-DDPM & 100\% & \resultmeanstd{\mathbf{0.263}}{0.289} & 90\% & \resultmeanstd{2.470}{6.470} & 100\% (30/30) & \resultmeanstd{2.339}{1.464} \\
\bottomrule
\end{tabular}
\par\smallskip
\end{table}
We collect 42 demonstrations in real-world with target positions in an ID region in the robot-base frame, whose coordinate bounds are
\(x\in[21.09,53.76]\,\mathrm{cm}\) and
\(y\in[5.23,37.63]\,\mathrm{cm}\), and split them into 38 training trajectories and 4 validation trajectories. The OOS goals lie in a disjoint region with bounds
\(x\in[33.74,51.01]\,\mathrm{cm}\) and
\(y\in[-18.44,-5.91]\,\mathrm{cm}\)
(Fig.~\ref{fig:kinova-training-test}). In the Real-to-Sim evaluation, results use three training seeds with 30 ID and 30 OOS goals per seed. A trial succeeds if the object is placed in the bowl. Placement distance measures the distance from the object's final position to the target. For the real-world evaluation, we test TGM
on the same 30 OOS targets used in simulation, with one trial per target.

At rollout step $\ell$, all methods use the same relative-goal encoding
$x_\ell=[e_\ell,g_\ell,p_{\mathrm{target}}-e_\ell]$, where
$e_\ell\in\mathbb{R}^3$ is the absolute end-effector position,
$g_\ell$ is the gripper state, and $p_{\mathrm{target}}$ is the bowl position. This encoding does not eliminate the test distribution shift: both the absolute end-effector position and the relative goal displacement can lie outside their training ranges. As the end effector approaches an OOS bowl, the relative goal displacement may move closer to its training range, while the absolute end-effector position moves farther outside. Thus, this representation balances state and goal extrapolation over the rollout, helping keep query–anchor displacements within the marginal support, while the full conditional input remains out of support.

The results are summarized in Table~\ref{tab:real_world_main_results}. TGM-DDPM achieves $90\%$ OOS success, compared with $72.2\%$ for Bilinear Transduction and $0\%$ for both SP-FM and Conditional DDPM, also reducing OOS placement distance. TGM-Flow achieves $100\%$ OOS success with two integration steps and a final object-placement distance of $0.393\mathbin{\pm}0.441\,\mathrm{cm}$, but its performance degrades with longer sampling trajectories. The detail of the sampling-step ablation is in Appendix~\ref{sec:kinova-flow-steps}. In the Real-World evaluation, both TGM-Flow and TGM-DDPM achieve $100\%$ placement success on the 30 OOS goals, with TGM-Flow achieving a lower end-effector error of $0.834\mathbin{\pm}0.453\,\mathrm{cm}$ compared to TGM-DDPM's $2.339\mathbin{\pm}1.464\,\mathrm{cm}$, aligning with the Real-to-Sim evaluation results. These results demonstrate that TGM can generalize to unseen goals in a real-world robotic manipulation task.

\FloatBarrier

\section{Discussion}
We introduced Transductive Generative Modeling (TGM), a framework that combines transductive reparameterization with conditional generative modeling for robot policy learning. TGM represents an unseen condition using a training-supported anchor and displacement, then applies a learned bilinear correction to the anchor-conditioned denoising or velocity field. We evaluate TGM across diverse robotic tasks involving different types of unseen conditions and demonstrate robust generalization beyond the training support. However, results also show that policy rollouts can leave the delta-representable range, where TGM’s underlying support assumption no longer holds. This motivates future work on multi-anchor selection and OOS detection to improve robustness and guide policy rollouts toward supported regions. TGM keypoint representation extends state space conditions to visual observations. Nevertheless, occlusion can compromise keypoint estimation, particularly in dynamic environments where task-relevant objects are intermittently obscured. Future work could incorporate temporal information to improve the robustness and consistency of keypoint estimates under partial observability.
\vspace{\baselineskip}

\noindent{\bf AI USE STATEMENT.} OpenAI ChatGPT and Anthropic Claude Code assisted with portions of simulation and Kinova deployment code, visualization, bash scripts, and unit tests. All AI-assisted code was reviewed and verified by the authors. OpenAI ChatGPT was also used to polish the writing. 

\section*{Acknowledgments}

We thank Junyan Jiang for helpful discussions and insightful feedback. This work was supported in part by funding from the Office of Naval Research under grant N00014-23-1-2590, the Department of Energy under grant DE-SC0026902, the National Science Foundation under grant DMS-2310831, DMS-2428059, IIS-2435696, IIS-2440954, Two Sigma Investments LP, and LG Management Development Institute AI Research. Any opinions, findings, and conclusions or recommendations expressed in this material are those of the authors and do not necessarily reflect the views of the sponsors.

\bibliographystyle{unsrtnat}
\begingroup
\setlength{\bibsep}{0.4em}
\bibliography{references_arxiv}
\endgroup

\clearpage
\appendix
\raggedbottom

\addtocontents{toc}{\protect\setcounter{tocdepth}{2}}
\begingroup
  \setlength{\parskip}{0pt}
  \hypersetup{linkcolor=black,linktoc=page}
  \section*{Appendix}
  \hrule height 0.4pt
  \vspace{0.5em}
  \makeatletter
  \@starttoc{toc}
  \makeatother
  \par\vspace{0.75em}
  \hrule height 0.4pt
\endgroup

\section{Theoretical Analysis}
\label{sec:appendix}
\label{sec:theoretical-analysis}
\subsection{Expressivity of Multi-Output Bilinear Transduction}
\label{sec:bilinear-expressivity}
We characterize the relative expressivity of bilinear transduction (BT) in
Eq.~\eqref{eq:bilinear-transduction} and multi-output bilinear
transduction (MBT) in Eq.~\eqref{eq:bilinear_element}.
For fixed input domains and output dimension $m$,
the classes $\mathcal F_{\mathrm{bt}}(r)$ and $\mathcal F_{\mathrm{mbt}}(r)$
are the sets of maps representable by BT and MBT, respectively, when the latent space dimension is $r$. Both
classes allow unrestricted scalar factors, and MBT permits any output linear combination
$W\in\mathbb R^{m\times r}$. Recall latent dimension $r$ counts components per output for BT
and shared products for MBT, $m$ is the output dimension. With slight abuse of notation, we denote by $|\theta|$ the number of parameters in an individual scalar component function and assume it is the same across functions.

\begin{center}
\begin{tabular}{@{}llcc@{}}
\toprule
Function class & Product count & \# of component functions & All parameters \\
\midrule
$\mathcal F_{\mathrm{mbt}}(r)$  & $r$ shared across all outputs  & $2r$  & $2r|\theta|+mr$ \\
$\mathcal F_{\mathrm{bt}}(r)$   & $r$ per output ($rm$ in total) & $2rm$ & $2rm|\theta|$ \\
$\mathcal F_{\mathrm{mbt}}(rm)$ & $rm$ shared across all outputs & $2rm$ & $2rm|\theta|+rm^2$ \\
\bottomrule
\end{tabular}
\end{center}

Note that $\mathcal F_{\mathrm{bt}}(r)$  and $\mathcal F_{\mathrm{mbt}}(rm)$ have the same total number of component functions.
The full trainable parameter count depends on the embedding-network architecture.
When $m=1$, the weights in $W$ can be absorbed into the anchor factors,
so the two classes coincide at the same width.

\begin{proposition}[Expressivity of BT and MBT]
\label{prop:bilinear-expressivity}
For integers $r\ge1$ and $m>1$, suppose there are at least $r+1$ distinct
possible anchor values and at least $r+1$ distinct possible displacement values. Then
\begin{equation}
 \mathcal F_{\mathrm{mbt}}(r)
 \subsetneq\mathcal F_{\mathrm{bt}}(r)
 \subsetneq\mathcal F_{\mathrm{mbt}}(rm).
 \label{eq:appendix-bilinear-containment}
\end{equation}
\end{proposition}

\begin{proof} Let $r$ and $R$ denote the latent dimensions of BT and MBT,
respectively, and let $m$ denote the output dimension.
For each output $k=1,\ldots,m$,  we
evaluate output $k$ on a grid of $n=r+1$ anchors $x_1^a,\ldots,x_n^a$ and $n$ displacements $\Delta x_1,\ldots,\Delta x_n$ and represent it as an $n\times n$ output matrix $H_k$.
Eq.~\eqref{eq:bilinear-transduction} for BT
and Eq.~\eqref{eq:bilinear_element} for MBT give the output matrices
\begin{align}
H_k^{\mathrm{BT}}
&= \sum_{i=1}^{r}
   \bigl([f_{\theta,k}(x_1^a)]_i,\ldots,[f_{\theta,k}(x_n^a)]_i\bigr)^{\top}
   \bigl([g_{\theta,k}(\Delta x_1)]_i,\ldots,[g_{\theta,k}(\Delta x_n)]_i\bigr),
   \quad \operatorname{rank}(H_k^{\mathrm{BT}})\le r,
   \label{eq:bt-output-matrix}\\
H_k^{\mathrm{MBT}}
&= \sum_{i=1}^{R} W_{ki} A_i,
   \qquad \operatorname{rank}(H_k^{\mathrm{MBT}})\le R.
   \label{eq:mbt-output-matrix}
\end{align}
BT uses separate outer products for each output. In MBT, each entry of the matrix $A_i$
is the $i$th coordinate of the elementwise product
$f_\theta(x^a)\odot g_\theta(\Delta x)$ in Eq.~\eqref{eq:bilinear_element},
evaluated at the anchor for that row and the displacement for that column. We will consider two cases.

\textbf{Case 1} ($R=r$). We show
$\mathcal F_{\mathrm{mbt}}(r)\subsetneq\mathcal F_{\mathrm{bt}}(r)$.

For inclusion, BT reproduces each MBT output $k$ by choosing
$[f_{\theta,k}(x^a)]_i=W_{ki}[f_\theta(x^a)]_i$ and
$[g_{\theta,k}(\Delta x)]_i=[g_\theta(\Delta x)]_i$.
For strictness, consider $H_k$, the matrix for output
$k$ defined above. By Eq.~\eqref{eq:mbt-output-matrix}, MBT
output matrices $H_1$ and $H_2$ use the same $r$ matrices $A_i$, each of rank at most one. Hence
\begin{equation}
  H_1+H_2=\sum_{i=1}^r (W_{1i}+W_{2i})A_i,
  \qquad \operatorname{rank}(H_1+H_2)\le r.
  \label{eq:mbt-sum-rank}
\end{equation}
For BT, we construct two output matrices $H_1$ and $H_2$ using different anchor and
displacement embeddings. For the output $H_1$, choose
\begin{equation}
  [f_{\theta,1}(x^a)]_i=\mathbf{1}\{x^a=x_i^a\},
  \qquad
  [g_{\theta,1}(\Delta x)]_i=\mathbf{1}\{\Delta x=\Delta x_i\},
  \quad i=1,\ldots,r,
\end{equation}
where $\mathbf{1}$ is the indicator function.
Each component $i$ contributes a rank-one matrix whose only nonzero
entry is a one at the $i$th diagonal position. By Eq.~\eqref{eq:bt-output-matrix}, we obtain
\begin{equation}
  H_1^{\mathrm{BT}}
  =\begin{pmatrix}
    I_r & 0 \\
    0 & 0_{n-r \times n-r}
  \end{pmatrix},
\end{equation}
For the output $H_2$, we choose, for $i=1,\ldots,r$,
\begin{equation}
  [f_{\theta,2}(x^a)]_i=
  \begin{cases}
    \mathbf{1}\{x^a=x_n^a\}, & i=1,\\
    0, & \text{otherwise},
  \end{cases}
  \qquad
  [g_{\theta,2}(\Delta x)]_i=
  \begin{cases}
    \mathbf{1}\{\Delta x=\Delta x_n\}, & i=1,\\
    0, & \text{otherwise}.
  \end{cases}
\end{equation}
The resulting matrix has a single nonzero entry of value one
at the $n$th diagonal position. Hence,
\begin{equation}
  H_2^{\mathrm{BT}}
  =\begin{pmatrix}
    0_{n-1\times n-1} & 0\\
    0 & 1
  \end{pmatrix}.
\end{equation}
Consequently,
$\operatorname{rank}(H_1^{\mathrm{BT}}+H_2^{\mathrm{BT}})=r+1$,
which exceeds the MBT rank bound in Eq.~\eqref{eq:mbt-sum-rank}.
This establishes the strict inclusion
$\mathcal F_{\mathrm{mbt}}(r)\subsetneq\mathcal F_{\mathrm{bt}}(r)$.

\textbf{Case 2} ($R=rm$). We show
$\mathcal F_{\mathrm{bt}}(r)\subsetneq\mathcal F_{\mathrm{mbt}}(rm)$.

For inclusion, given any BT function mapping, we construct the MBT embeddings
by concatenating the per-output BT embeddings.
For each output $k=1,\ldots,m$ and component $i=1,\ldots,r$,
choose
\begin{equation}
  [f_\theta(x^a)]_{(k-1)r+i}
  =[f_{\theta,k}(x^a)]_i,
  \qquad
  [g_\theta(\Delta x)]_{(k-1)r+i}
  =[g_{\theta,k}(\Delta x)]_i.
\end{equation}
Choose a block-diagonal output weight matrix
$W\in\mathbb R^{m\times rm}$ with each diagonal block equal to
$\mathbf 1_r^\top$, where $\mathbf 1_r\in\mathbb R^r$ denotes
the vector of ones.
The $k$th row of $W$ sums the $r$ products associated with
the $k$th BT output. Consequently,
\begin{equation}
  [W(f_\theta(x^a)\odot g_\theta(\Delta x))]_k
  =\sum_{i=1}^{r}
  [f_{\theta,k}(x^a)]_i[g_{\theta,k}(\Delta x)]_i
  =\langle f_{\theta,k}(x^a),g_{\theta,k}(\Delta x)\rangle.
\end{equation}
Thus, $\mathcal F_{\mathrm{bt}}(r)
\subseteq\mathcal F_{\mathrm{mbt}}(rm)$.

For strictness, we construct an MBT output matrix whose rank
exceeds the BT rank bound in Eq.~\eqref{eq:bt-output-matrix}.
Since $n=r+1\le rm$, we construct the shared MBT embeddings
$f_\theta(x^a),g_\theta(\Delta x)\in\mathbb R^{rm}$
by choosing, for each component $i=1,\ldots,rm$,
\begin{equation}
  [f_\theta(x^a)]_i=
  \begin{cases}
    \mathbf 1\{x^a=x_i^a\}, & i\le n,\\
    0, & i>n,
  \end{cases}
  \qquad
  [g_\theta(\Delta x)]_i=
  \begin{cases}
    \mathbf 1\{\Delta x=\Delta x_i\}, & i\le n,\\
    0, & i>n.
  \end{cases}
\end{equation}
Each of the first $n$ components contributes a rank-one matrix
$A_i$ with a one at the $i$th diagonal entry and zeros
elsewhere. The remaining components contribute zero matrices.
Choose $W_{1i}=1$ for all $i=1,\ldots,rm$ and
$W_{ki}=0$ for all $k>1$, so that the first MBT output
sums all shared components. The first MBT output therefore sums all
$n$ nonzero rank-one matrices. By
Eq.~\eqref{eq:mbt-output-matrix}, we obtain
\begin{equation}
  H_1^{\mathrm{MBT}}
  =\sum_{i=1}^{rm}W_{1i}A_i
  =\sum_{i=1}^{n}A_i
  =I_n.
\end{equation}
Consequently, $\operatorname{rank}(H_1^{\mathrm{MBT}})=r+1$,
which exceeds the BT per-output rank bound of $r$ in
Eq.~\eqref{eq:bt-output-matrix}.
This establishes the strict inclusion
$\mathcal F_{\mathrm{bt}}(r)
\subsetneq\mathcal F_{\mathrm{mbt}}(rm)$.
\end{proof}

\subsection{TGM-Flow: Formulation and Algorithms}
\label{sec:tgm-flow}

\begin{figure}[H]
\centering
\begin{minipage}[t]{0.485\textwidth}
\vspace{0pt}
\captionsetup{hypcap=false,type=algorithm}
\algrenewcommand\algorithmicindent{1em}
\begin{algorithm}[H]
\caption{TGM-Flow Training}
\label{alg:tgm-flow-train}
\footnotesize
\renewcommand{\baselinestretch}{0.90}\selectfont
\raggedright
\begin{algorithmic}[1]
\Require Data $\mathcal D$; anchor weight $\lambda_a$
\For{each optimization step}
    \State Sample anchor $(x^a,y^a)$ and query
    $(x^\star,y^\star)$ from $\mathcal D$
    \State $\Delta x\gets x^\star-x^a$
    \State Sample time $t\sim\operatorname{Unif}[0,1)$
    \State Sample $\varepsilon^a,\varepsilon^\star
    \overset{\mathrm{i.i.d.}}{\sim}\mathcal N(0,I)$
    \State Interpolate between noise and data:
    \Statex \hspace{\algorithmicindent}$y_t^a\gets
    (1-t)\varepsilon^a+t y^a$ \hspace{\algorithmicindent}$y_t^\star\gets
    (1-t)\varepsilon^\star+t y^\star$
    \State Velocity targets:
    $v^a\gets y^a-\varepsilon^a$,
    $v^\star\gets y^\star-\varepsilon^\star$
    \Statex \hspace{\algorithmicindent}$\displaystyle
    \mathcal L_a\gets
    \left\|V_\theta(y_t^a,t,x^a)-v^a\right\|_2^2$   \Comment{Anchor loss}
    \State $V_{t,q}^\theta\gets
    V_\theta(y_t^\star,t,x^a)$
    \State $\bar h_{t,q}^{M,\theta}\gets W\!\left[
    f_t^\theta(y_t^\star,t,x^a)
    \odot g_t^\theta(\Delta x)\right]$
    \State $\mathcal L_q\gets
    \left\|V_{t,q}^\theta+\bar h_{t,q}^{M,\theta}-v^\star\right\|_2^2$ \Comment{Query loss}
    \State Update $\theta$ using
    $\mathcal L_q+\lambda_a\mathcal L_a$
\EndFor
\end{algorithmic}
\end{algorithm}
\end{minipage}\hfill
\begin{minipage}[t]{0.485\textwidth}
\vspace{0pt}
\captionsetup{hypcap=false,type=algorithm}
\algrenewcommand\algorithmicindent{1em}
\begin{algorithm}[H]
\caption{TGM-Flow Inference}
\label{alg:tgm-flow-sample}
\footnotesize
\renewcommand{\baselinestretch}{0.90}\selectfont
\raggedright
\begin{algorithmic}[1]
\Require Query $x^\star$; anchor pool $\mathcal X_{\mathcal D}$;
trained velocity predictor $V_\theta$ and transductive correction;
number of Euler steps $K\geq1$
\State $x^a\gets\arg\min_{x\in\mathcal X_{\mathcal D}}d(x^\star,x)$;
$\Delta x\gets x^\star-x^a$
\State Sample $y^{(0)}\sim\mathcal N(0,I)$
\State $\Delta t\gets1/K$
\For{$k=0,\ldots,K-1$}
    \State $t_k\gets k\Delta t$
    \State $V_{k,q}^\theta\gets
    V_\theta(y^{(k)},t_k,x^a)$
    \State $\bar h_{k,q}^{M,\theta}\gets W\!\left[
    f_{t_k}^\theta(y^{(k)},t_k,x^a)
    \odot g_{t_k}^\theta(\Delta x)\right]$
    \State $u_k^\star\gets
    V_{k,q}^\theta+\bar h_{k,q}^{M,\theta}$
    \State $y^{(k+1)}\gets y^{(k)}+\Delta t\,u_k^\star$
\EndFor
\State \Return $y^{(K)}$
\end{algorithmic}
\end{algorithm}
\end{minipage}
\end{figure}

TGM-Flow replaces the denoiser in Eq.~\eqref{eq:bilinear_velocity_parameterization}
with a velocity predictor while retaining the anchor-conditioned predictor
and bilinear correction. For flow matching, we write the Gaussian conditional probability path as
$y_t=a_t y+b_t\varepsilon$, where $y$ is the clean output,
$\varepsilon\sim\mathcal N(0,I_m)$, and $t\in[0,1]$ is continuous flow time.
The coefficients $a_t$ and $b_t$ are continuously differentiable signal and noise schedules.
For DDPM, $a_t=\sqrt{\bar\alpha_t}$ and $b_t=\sqrt{1-\bar\alpha_t}$ with $t$ decreasing toward the clean sample, which recovers Eq.~\eqref{eq:ddpm_y0_score} from Eq.~\eqref{eq:flow_clean_output_score}; for rectified flow, $a_t=t$ and $b_t=1-t$ with $t$ increasing toward it.
For interior times with $a_t,b_t>0$, the conditional marginal velocity satisfies
\begin{equation}
u_t^{\mathrm{target}}(y_t\mid x)
=
c_t y_t+d_t\nabla_{y}\log p_t(y_t\mid x),
\label{eq:cfm_conditional_velocity}
\end{equation}
where
$c_t=\dot a_t/a_t$ and
$d_t=c_t b_t^2-b_t\dot b_t$.
The Gaussian denoising identity underlying Eq.~\eqref{eq:ddpm_y0_score}
has the following form for this path:
\begin{equation}
\mathbb E[y\mid y_t,x]
=\frac{y_t+b_t^2\nabla_{y}\log p_t(y_t\mid x)}{a_t}.
\label{eq:flow_clean_output_score}
\end{equation}
Since Eq.~\eqref{eq:cfm_conditional_velocity} relates the target velocity to the log-density gradient $\nabla_{y_t}\log p_t(y_t\mid x)$ in the same way that Eq.~\eqref{eq:ddpm_y0_score} relates the clean-output predictor, the same Taylor interpretation in Sec.~\ref{sec:transductive-generative-modeling} applies to the target velocity.
During inference, sampling starts from $y_{t=0}\sim\mathcal N(0,I_m)$ and proceeds from $t=0$ to $1$ by numerically integrating the corrected velocity field,
\begin{equation}
\frac{d y_t}{dt}=u_t^\theta(y_t\mid x),
\qquad t:0\rightarrow 1.
\label{eq:flow_reverse_process}
\end{equation}

\paragraph{Training and sampling.}
Algorithms~\ref{alg:tgm-flow-train} and~\ref{alg:tgm-flow-sample}
use the rectified-flow schedules $a_t=t$ and $b_t=1-t$ with a shared flow time.
Here, $y^a$ and $y^\star$ are clean training outputs, $V_\theta$ is the
anchor-conditioned velocity predictor, and $y^{(k)}$ is the sample after
$k$ Euler steps. The anchor and conditioning displacement remain fixed
throughout generation.

\clearpage
\section{Additional Results}
\label{sec:additional-results}
\subsection{In-Distribution Benchmark Results}
\label{sec:manipulation-id}

{Table~\ref{tab:manipulation_id_results} reports the in-distribution (ID) counterpart of
Table~\ref{tab:manipulation_results}: the final distance to the goal for the ID test set of each task.
The Expert$^{\dagger}$ and Bilinear Transduction$^{\dagger}$ results for Reach, Push, Slider, and Adroit
are taken from Table~5 in the appendix of Netanyahu et~al.~\cite{2023-netanyahu-agrawal-Learning-to-Extrapolate-A-Transductive-Approach}.
All methods achieve comparable ID performance, while TGM outperforms the baseline methods on OOS tasks.}

\begin{table}[H]
\centering
\captionsetup{justification=raggedright,singlelinecheck=false}
\caption{\small{ID final distance to the goal for the tasks of Table~\ref{tab:manipulation_results}. Entries report means with standard deviations in subscripts.}}
\label{tab:manipulation_id_results}
\renewcommand{\arraystretch}{1.30}
\setlength{\tabcolsep}{8pt}
{%
\resizebox{\textwidth}{!}{%
\begin{tabular}{lcccccccc}
\toprule
\multicolumn{1}{c}{\raisebox{0.5em}{\textbf{Task}}}
& \raisebox{0.5em}{\textbf{Expert$^{\dagger}$}}
& \shortstack{\textbf{Bilinear}\\\textbf{Transduction}$^{\dagger}$}
& \raisebox{0.5em}{\textbf{SP-FM}}
& \shortstack{\textbf{Conditional}\\\textbf{DDPM}}
& \raisebox{0.5em}{\textbf{TGM-Flow}}
& \raisebox{0.5em}{\textbf{TGM-DDPM}}
& \shortstack{\textbf{TGM-Flow}\\\textbf{(Image)}}
& \shortstack{\textbf{TGM-DDPM}\\\textbf{(Image)}} \\
\hline
Reach
& \resultmeanstd{0.006}{0.008}
& \resultmeanstd{\mathbf{0.005}}{0.005}
& \resultmeanstd{\mathbf{0.005}}{0.005}
& \resultmeanstd{\mathbf{0.005}}{0.005}
& \resultmeanstd{\mathbf{0.005}}{0.005}
& \resultmeanstd{\mathbf{0.005}}{0.005}
& \resultmeanstd{0.006}{0.005}
& \resultmeanstd{0.005}{0.005} \\
Push
& \resultmeanstd{0.012}{0.001}
& \resultmeanstd{0.016}{0.007}
& \resultmeanstd{\mathbf{0.013}}{0.002}
& \resultmeanstd{\mathbf{0.013}}{0.002}
& \resultmeanstd{\mathbf{0.013}}{0.002}
& \resultmeanstd{\mathbf{0.013}}{0.002}
& \resultmeanstd{0.014}{0.002}
& \resultmeanstd{0.014}{0.002} \\
Slider
& \resultmeanstd{0.105}{0.066}
& \resultmeanstd{0.170}{0.092}
& \resultmeanstd{0.101}{0.065}
& \resultmeanstd{\mathbf{0.099}}{0.064}
& \resultmeanstd{0.103}{0.059}
& \resultmeanstd{0.112}{0.061}
& --
& -- \\
Adroit
& \resultmeanstd{0.035}{0.015}
& \resultmeanstd{0.047}{0.024}
& \resultmeanstd{\mathbf{0.036}}{0.016}
& \resultmeanstd{\mathbf{0.036}}{0.015}
& \resultmeanstd{\mathbf{0.036}}{0.016}
& \resultmeanstd{0.037}{0.016}
& \resultmeanstd{0.037}{0.016}
& \resultmeanstd{0.033}{0.015} \\
Puck
& \resultmeanstd{0.010}{0.006}
& \resultmeanstd{0.008}{0.006}
& \resultmeanstd{0.020}{0.018}
& \resultmeanstd{0.011}{0.008}
& \resultmeanstd{\mathbf{0.006}}{0.004}
& \resultmeanstd{0.007}{0.005}
& \resultmeanstd{0.011}{0.009}
& \resultmeanstd{0.012}{0.009} \\
\bottomrule
\end{tabular}%
}}
\end{table}
\FloatBarrier

\subsection{Dubins OOS Performance}
\label{sec:dubins-pooled-oos}

\begin{table}[H]
\centering
\captionsetup{justification=raggedright,singlelinecheck=false}
\caption{{Average Dubins OOS results for
$o_y\in\{-0.1,-0.2,-0.3,-0.4,-0.5\}$. Each method includes 600 rollouts:
four training seeds, five obstacle positions, and 30 rollouts per setting.
Entries report means with standard deviations in subscripts.
}}
\label{tab:dubins_pooled_oos}
\small
{%
\begin{tabular}{@{}lccc@{}}
\toprule
Method & Final distance $\downarrow$ & Collisions $\downarrow$ & Collision rate $\downarrow$ \\
\midrule
Bilinear Transduction & \resultmeanstd{0.742}{{0.986}} & $20/600$ & $3.33\%$ \\
Conditional DDPM & \resultmeanstd{0.997}{{1.046}} & $170/600$ & $28.33\%$ \\
SP-FM & \resultmeanstd{1.488}{{1.160}} & $190/600$ & $31.67\%$ \\
\midrule
TGM-Flow & \resultmeanstd{0.483}{{0.696}} & $12/600$ & $2.00\%$ \\
TGM-DDPM & \resultmeanstd{0.390}{{0.536}} & $5/600$ & $0.83\%$ \\
TGM-Flow (Image) & \resultmeanstd{0.465}{{0.797}} & $\mathbf{0/600}$ & $\mathbf{0.00\%}$ \\
TGM-DDPM (Image) & \resultmeanstd{\mathbf{0.383}}{{0.456}} & $4/600$ & $0.67\%$ \\
\bottomrule
\end{tabular}%
}
\end{table}

\begin{table}[H]
\centering
\captionsetup{justification=raggedright,singlelinecheck=false}
\caption{\small{Dubins results at $o_y=-0.5$ for delta-representable
trajectories and out-of-delta-representable support (OODS) trajectories.}}
\label{tab:dubins_delta_coverage}
\footnotesize
\setlength{\tabcolsep}{4pt}
\resizebox{0.7\columnwidth}{!}{%
{%
\begin{tabular}{@{}lcccc@{}}
\toprule
& \multicolumn{2}{c}{Delta-representable Trajectories}
& \multicolumn{2}{c}{OODS Trajectories} \\
\cmidrule(lr){2-3} \cmidrule(lr){4-5}
Method
& Dist.\ $\downarrow$ & Coll.\ (\%) $\downarrow$
& Dist.\ $\downarrow$ & Coll.\ (\%) $\downarrow$ \\
\midrule
Bilinear Transduction
& \resultmeanstd{0.258}{{0.319}} & $\mathbf{0.0}$
& \resultmeanstd{0.830}{{0.863}} & $6.2$ \\
TGM-Flow
& \resultmeanstd{\mathbf{0.091}}{{0.006}} & $\mathbf{0.0}$
& \resultmeanstd{0.861}{{0.971}} & $3.0$ \\
TGM-DDPM
& \resultmeanstd{0.093}{{0.006}} & $\mathbf{0.0}$
& \resultmeanstd{\mathbf{0.454}}{{0.501}} & $\mathbf{0.0}$ \\
\bottomrule
\end{tabular}%
}}
\end{table}
\FloatBarrier
\clearpage
\subsection{PushT OOS Final States Visualization}
\label{sec:pusht-final-states}
\begin{figure}[htbp]
  \centering
  \begin{subfigure}[t]{0.49\linewidth}
    \centering
    \includegraphics[width=\linewidth]{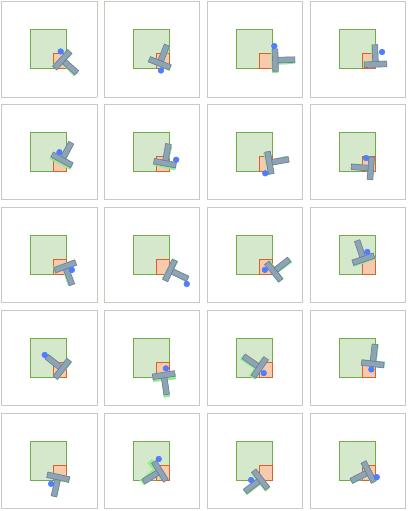}
    \caption{TGM-DDPM}
    \label{fig:pusht_oos_final_ddpm}
  \end{subfigure}\hfill
  \begin{subfigure}[t]{0.49\linewidth}
    \centering
    \includegraphics[width=\linewidth]{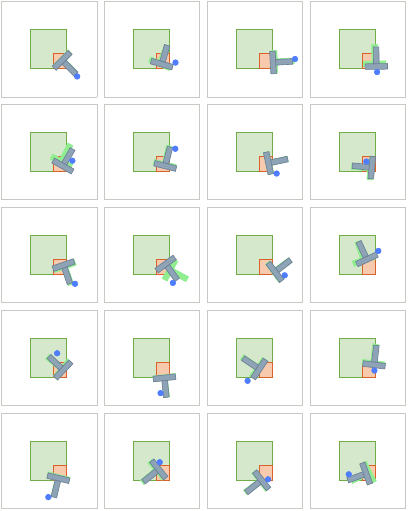}
    \caption{TGM-Flow}
    \label{fig:pusht_oos_final_flow}
  \end{subfigure}
  \caption{\footnotesize PushT: final states of the 20 OOS episodes (seed 0), TGM-DDPM (left) and TGM-Flow (right).}
  \label{fig:pusht_oos_final}
\end{figure}

Figures~\ref{fig:pusht_oos_final_ddpm} and~\ref{fig:pusht_oos_final_flow} show the final state of every OOS episode of the first training seed for TGM-DDPM and TGM-Flow, complementing the statistics in Table~\ref{tab:pusht_results}. Each panel is the full $512\times512$ px board drawn as the simulator renders it: the light-green T is the target goal pose, the gray T is the final pose of the block and the blue disc is the pusher. The green square is the range of training goals and the orange square is the OOS goal corner ($x, y > 280$ px).

\FloatBarrier

\clearpage
\subsection{Keypoint Prediction Heatmaps}
\label{sec:keypoint-heatmaps}
Figures~{\ref{fig:kp_heatmap_reach}--\ref{fig:kp_heatmap_pusht}} show initial images and the corresponding keypoint prediction heatmaps for the image-based policies. Predictor architectures and decoding procedures are described in Appendix~\ref{sec:model-architectures}, and training protocols in Appendix~\ref{sec:model-optimization}.

\noindent\begin{minipage}{\linewidth}
\begin{figure}[H]
  \centering
  \includegraphics[width=0.68\linewidth]{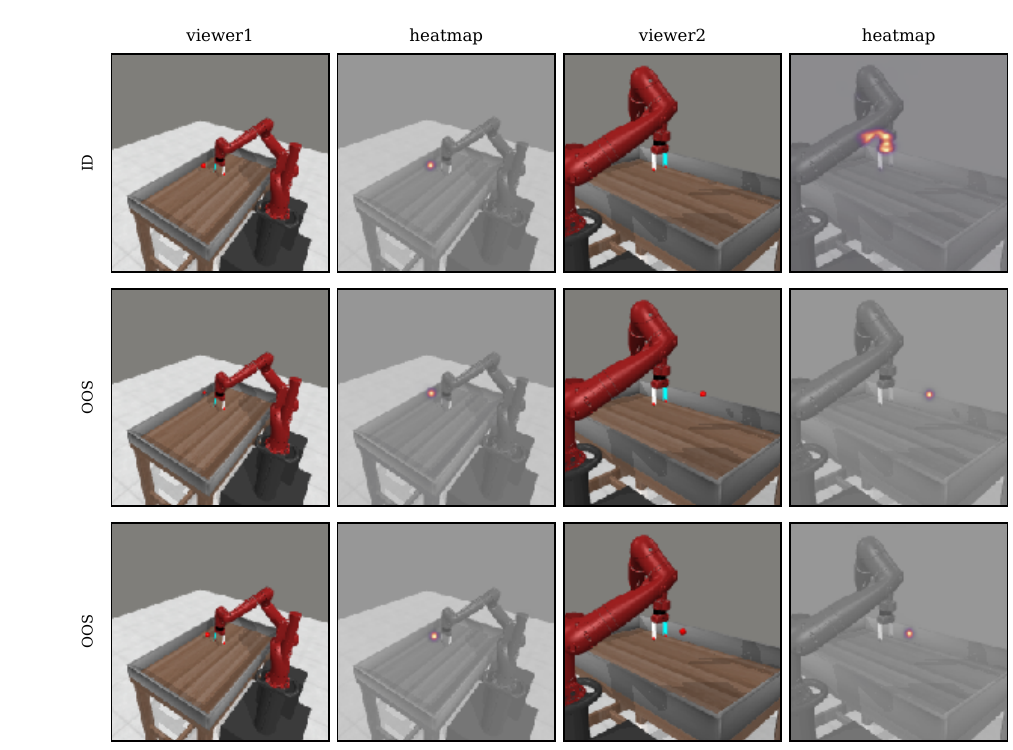}
  \caption{\footnotesize {Initial images and predictor heatmaps for Reach. The goal is used as the keypoint.}}
  \label{fig:kp_heatmap_reach}
\end{figure}
\end{minipage}
\par\medskip

\noindent\begin{minipage}{\linewidth}
\begin{figure}[H]
  \centering
  \includegraphics[width=0.68\linewidth]{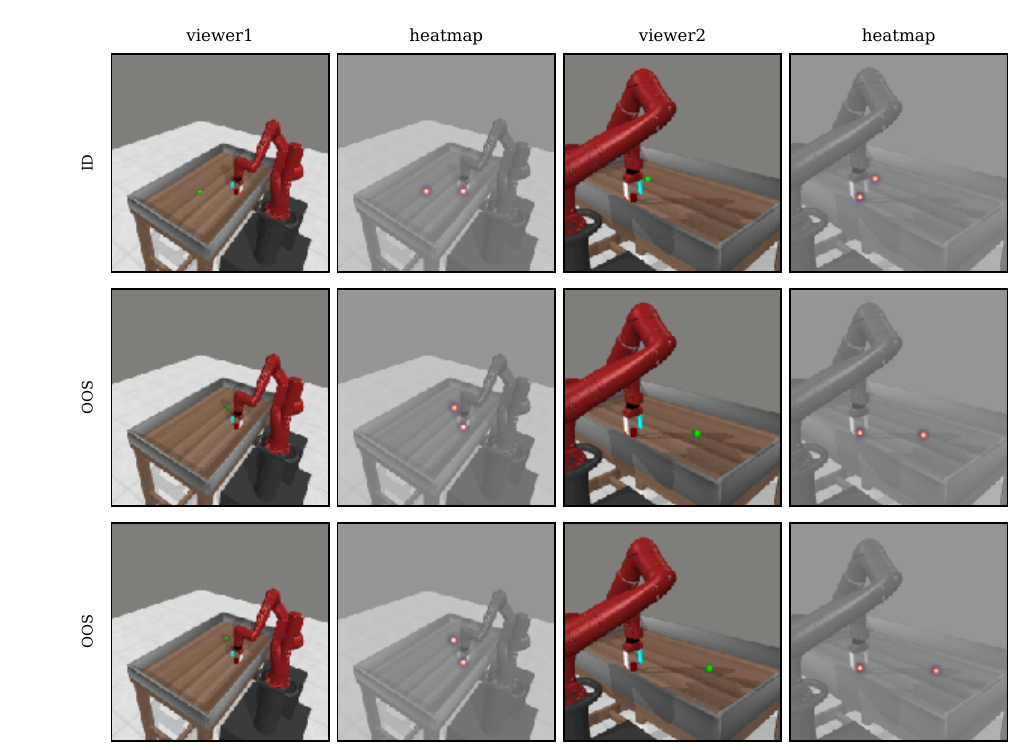}
  \caption{\footnotesize {Initial images and predictor heatmaps for Push. The object center and goal center are used as keypoints.}}
  \label{fig:kp_heatmap_push}
\end{figure}
\end{minipage}
\par\medskip

\noindent\begin{minipage}{\linewidth}
\begin{figure}[H]
  \centering
  \includegraphics[width=0.68\linewidth]{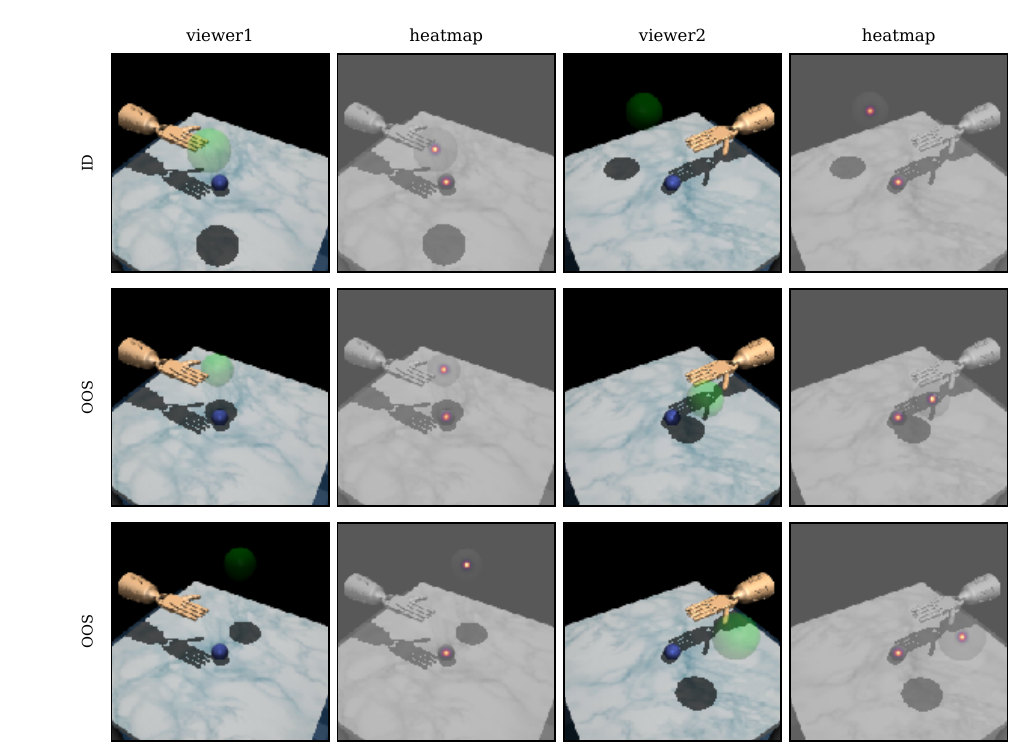}
  \caption{\footnotesize {Initial images and predictor heatmaps for Adroit. The ball and target are used as keypoints.}}
  \label{fig:kp_heatmap_adroit}
\end{figure}
\end{minipage}
\par\medskip

\noindent\begin{minipage}{\linewidth}
\begin{figure}[H]
  \centering
  \includegraphics[width=0.68\linewidth]{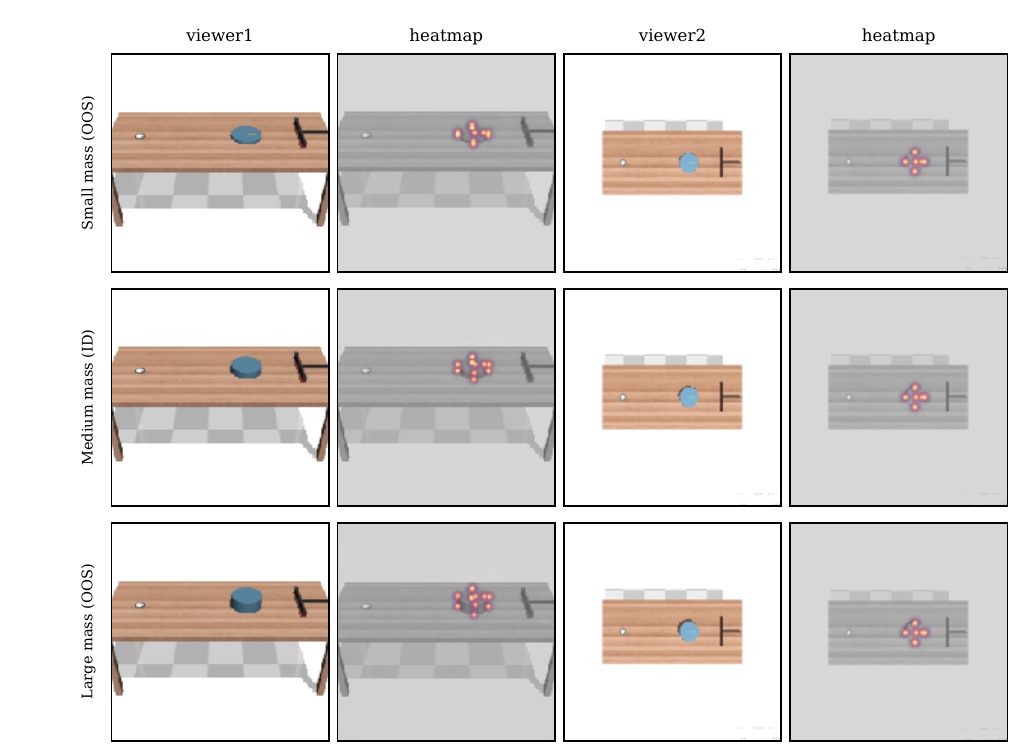}
  \caption{\footnotesize {Initial images and predictor heatmaps for Puck. Ten points on the puck rim are used as keypoints.}}
  \label{fig:kp_heatmap_puck}
\end{figure}
\end{minipage}
\par\medskip

\noindent\begin{minipage}{\linewidth}
\begin{figure}[H]
  \centering
  \includegraphics[width=0.34\linewidth]{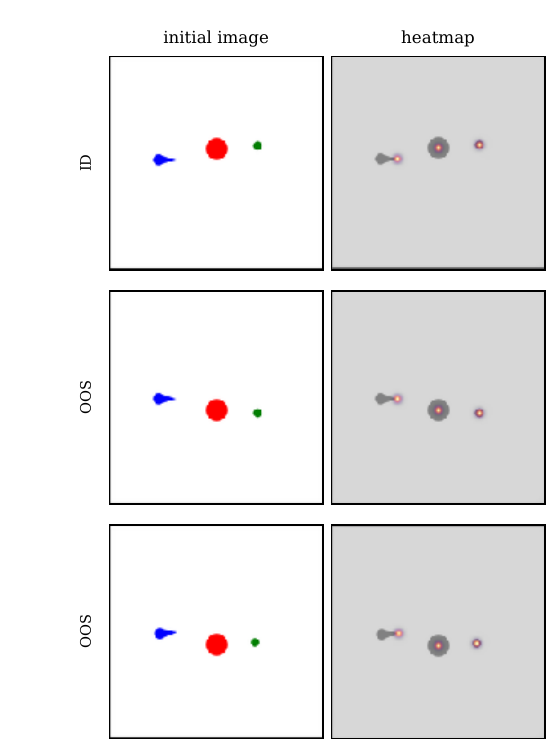}
  \caption{\footnotesize {Initial images and predictor heatmaps for Dubins. The goal, obstacle and car tip are used as keypoints.}}
  \label{fig:kp_heatmap_dubins}
\end{figure}
\end{minipage}
\par\medskip

\noindent\begin{minipage}{\linewidth}
\begin{figure}[H]
  \centering
  \includegraphics[width=0.64\linewidth]{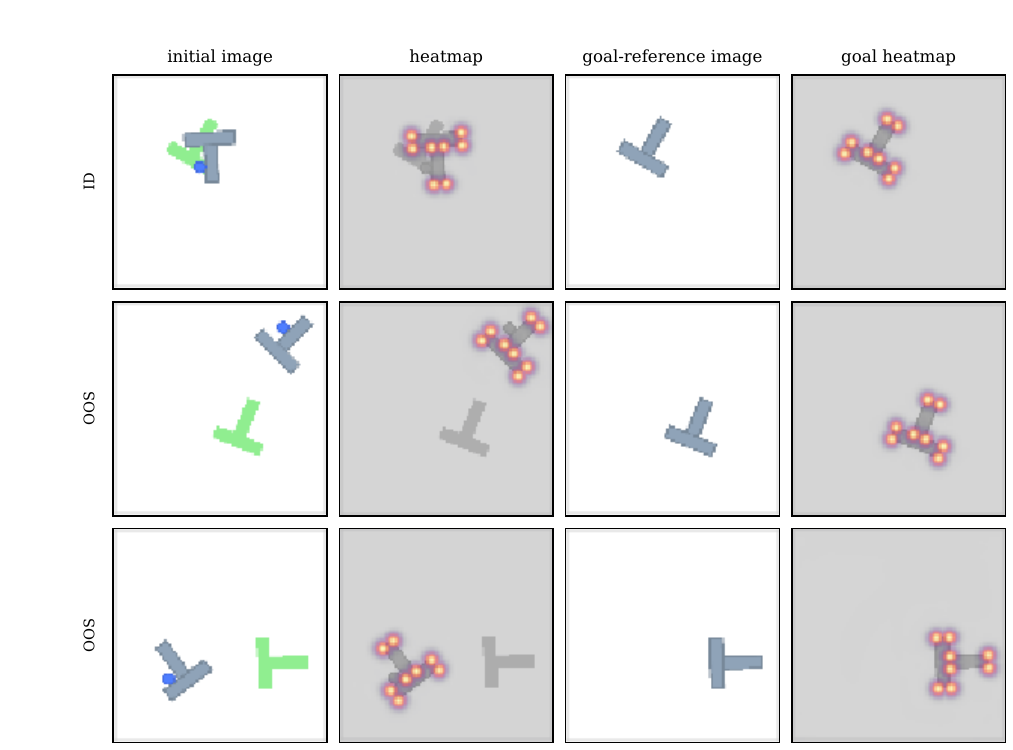}
  \caption{\footnotesize {Initial images and predictor heatmaps for PushT, using the eight T-block vertices as keypoints. The first pair shows the initial image and its heatmap, and the second pair shows the goal-reference image and its heatmap. The predicted goal vertices are used throughout the rollout.}}
  \label{fig:kp_heatmap_pusht}
\end{figure}
\end{minipage}

\clearpage

\subsection{Kinova: Sensitivity to Sampling Steps}
\label{sec:kinova-flow-steps}

\begin{figure}[htbp]
\centering
\includegraphics[width=\linewidth]{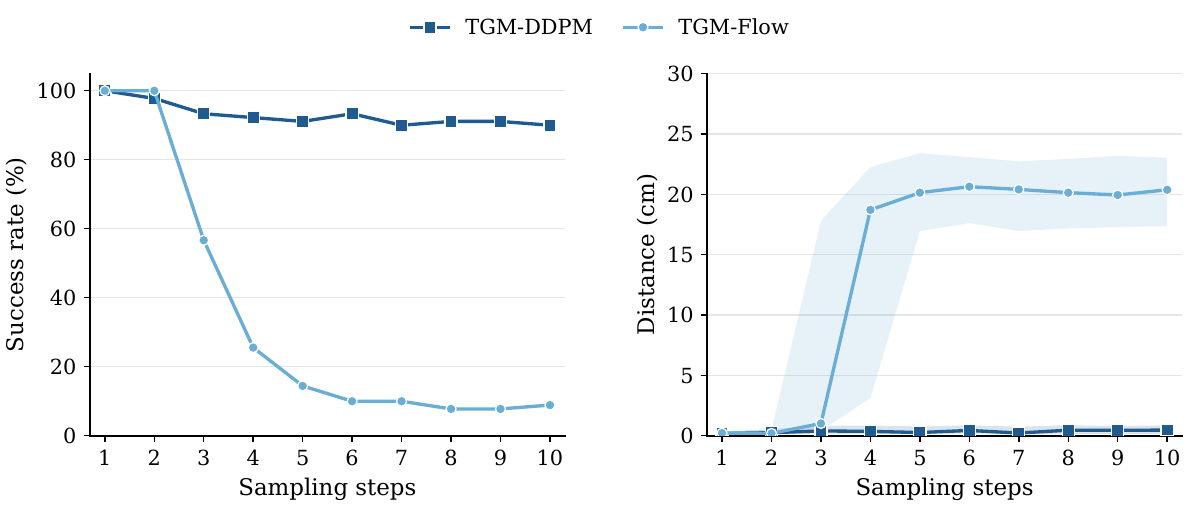}
\captionsetup{justification=raggedright,singlelinecheck=false}
\caption{\small{Kinova Real-to-Sim OOS success rate (left)
and final object-to-target distance (right) for TGM-DDPM and TGM-Flow
versus sampling steps.}}
\label{fig:kinova_sampling_steps}
\end{figure}

{Figure~\ref{fig:kinova_sampling_steps} compares the success
rates and final object-to-target distances of TGM-DDPM and TGM-Flow for $K=1,\ldots,10$
sampling steps in the Kinova Real-to-Sim OOS evaluation. These are
denoising updates for TGM-DDPM, trained with $T=10$ diffusion steps,
and Euler integration steps for TGM-Flow.} {For TGM-Flow, one and two Euler steps achieve $100\%$ OOS success, whereas
longer sampling trajectories have lower success and larger placement
errors. Repeated integration may compound prediction errors, while TGM-DDPM's denoising updates are trained to be robust to the noise level at each step.}

\clearpage
\section{Implementation Details}
\label{sec:implementation-details}

\subsection{Keypoint Prediction}
\label{sec:model-architectures}

\paragraph{Keypoint predictors.}
Each predictor is a U-Net that predicts one heatmap per keypoint and per camera view.
Keypoints are decoded by a soft-argmax of the heatmaps.
Examples of the predictions are shown in Appendix~\ref{sec:keypoint-heatmaps}.

\paragraph{Reach, Push, Adroit, and Puck.}
The predictors for the Image results in Table~\ref{tab:manipulation_results}
use two $192 \times 192$ views and a shared width-8 U-Net.
Reach predicts the goal keypoint, Push predicts the object-center and goal-center keypoints,
Adroit predicts the ball and target keypoints, and Puck predicts ten keypoints on the puck rim.

\paragraph{Dubins.}
Both TGM-Flow (Image) and TGM-DDPM (Image) in Table~\ref{tab:dubins_results}
use the same width-8 U-Net.
The predictor takes the environment's $192 \times 192$ top-down render
and predicts the goal, obstacle and car-tip keypoints.

\paragraph{PushT.}
The predictor for the image-based PushT results in Table~\ref{tab:pusht_results}
uses a single $96 \times 96$ top-down view and an RGB-only U-Net of base width 16
to predict the eight vertices of the T block.
Goal vertices are obtained once per episode by running the same predictor on a rendered goal-reference frame,
with the T placed at the goal pose and the pusher off screen.
These goal vertices are used throughout the rollout; the live frame is used only to predict the current T vertices.

\subsection{Keypoint Predictor Training and Optimization}
\label{sec:model-optimization}

\paragraph{Keypoint predictor training.}
The predictors are trained with a cross-entropy loss against Gaussian heatmap targets
center on the oracle keypoints.
For Reach, Push, and Adroit, the policies are trained on oracle keypoints and evaluated using predicted keypoints.
For Puck, the TGM policy are trained on the predictor's keypoints.

\end{document}